\documentclass{article} % For LaTeX2e
\usepackage{iclr2027_conference,times}

\usepackage{amsmath,amsfonts,bm}

\def\eqref#1{equation~\ref{#1}}
\def\1{\bm{1}}

\DeclareMathAlphabet{\mathsfit}{\encodingdefault}{\sfdefault}{m}{sl}
\SetMathAlphabet{\mathsfit}{bold}{\encodingdefault}{\sfdefault}{bx}{n}

\usepackage{hyperref}
\usepackage{url}
\usepackage{graphicx}
\usepackage{amsmath}
\usepackage{booktabs}
\usepackage{multirow}
\usepackage{bbm} 
\usepackage{algorithm}
\usepackage{algpseudocode}
\usepackage{float}
\usepackage{xcolor}
\title{DRAFT-Solver: Dynamic spaRse Attention via node
draFTing}

\author{%
Francesco Pio Ramunno$^{1}$,
Semin Kwak$^{1}$,
Greta Chiaravalli$^{1}$,
Francesco Di Stefano$^{1}$,\\
\textbf{Konstantina Kovani$^{1}$,
Micha{\l} Dyrek$^{1}$ \&
Lorenzo Servadei$^{2}$}\\[4pt]
{\small $^{1}$Sony Europe Ltd., Switzerland}\\
{\small $^{2}$Technical University of Munich, Germany}
}

\iclrfinalcopy % Uncomment for camera-ready version, but NOT for submission.
\begin{document}

\maketitle

\begin{abstract}
  Learning surrogate models for steady-state Partial Differential Equations (PDEs) on large unstructured meshes represents a challenging task because relevant interactions may span the entire domain,
while accurate predictions often require additional computation only
in localized, task-dependent regions. Dense attention captures
long-range dependencies but becomes impractical on large
discretizations, whereas sparse and multiscale approaches commonly
prescribe where fine-scale processing should occur using geometric or
physical priors. To address these limitations, we introduce DRAFT-Solver
(\textbf{D}ynamic spa\textbf{R}se \textbf{A}ttention via node
dra\textbf{FT}ing), a dual-scale architecture that learns its
computational allocation directly from data. DRAFT-Solver combines global
information exchange through softly constructed latent tokens with
fine-grained self-attention over a learned, fixed-budget subset of
nodes. Both token routing and node selection are trained end-to-end
without predefined surface regions or manually specified masks.  Across benchmarks spanning two- and three-dimensional aerodynamics, semiconductor-device simulation, and biomolecular electrostatics, DRAFT-Solver achieves competitive or improved performance relative to graph-, neural-operator-, and transformer-based baselines.
\end{abstract}

\section{Introduction}
Predicting physical fields around complex geometries is central to
engineering design, including aerodynamic analysis and semiconductor
device simulation~\citep{li2021fourierneuraloperatorparametric,samsung2023,qi2026spidersolver}.
Traditional numerical solvers provide high-fidelity solutions but are
often too expensive for large-scale design exploration~\citep{zienkiewicz_finite_2005}. Learning-based surrogates offer
substantially faster inference~\citep{geofno,gino,coral}, but scaling them to industrial unstructured
meshes remains challenging.

Realistic meshes may contain hundreds of thousands or millions of
nodes~\citep{zhou2026transolver3scalingtransformersolvers,pgdno}, making
dense self-attention prohibitively expensive. At the same time,
prediction difficulty is spatially non-uniform: boundaries, wakes,
material interfaces, and high-gradient regions often require greater
modeling capacity than smoother parts of the domain~\citep{qi2026spidersolver,zhao2026meshtok}. Existing approaches improve
scalability through local graph propagation, latent tokenization, or
geometry-informed multiscale decompositions~\citep{li2020neuraloperatorgraphkernel,transolver,upt}.
Together, these observations motivate combining efficient global
communication with sample-dependent fine-scale computation directly on
unstructured meshes, without prescribing where refinement should
occur.
%However, jointly learning efficient global communication and
%sample-dependent fine-scale computation directly on unstructured
%meshes remains underexplored.

To address these challenges, we introduce \textbf{DRAFT}-Solver
(\textbf{D}ynamic spa\textbf{R}se \textbf{A}ttention via node
dra\textbf{FT}ing), hereafter DRAFT.

DRAFT is a dual-scale surrogate that learns computational allocation
from data. Its \textit{coarse} pathway softly aggregates mesh nodes into
latent tokens, performs global self-attention in token space, and
routes the updated information back to every node. On the other hand, its \textit{fine} pathway
applies additional self-attention to a learned, fixed-budget subset of
nodes selected through differentiable hard routing. Both the token
assignments and fine-node selection are learned from data without
prescribing surface regions or geometric masks. Global physical
parameters condition every DRAFT block through Feature-wise Linear
Modulation (FiLM)~\citep{film,adaln}.
While its building blocks (soft token aggregation, top-$k$
selection with a straight-through estimator) are known, DRAFT addresses
a question existing mesh surrogates leave open: \emph{where} to spend
node-level computation. Token-based solvers treat all nodes
uniformly~\citep{transolver} and multiscale solvers prescribe
refinement regions from geometry~\citep{qi2026spidersolver}, whereas
DRAFT learns a sample-dependent refinement set end-to-end.

We evaluate DRAFT on four benchmarks: AirFRANS~\citep{airfrans} and
ShapeNet Car~\citep{shapenetcar} for aerodynamics, CMOS~\citep{kovani2026deep} for
semiconductor simulation, and SPACIER-M~\citep{wu2025spacier} for
biomolecular electrostatics. We also analyze its learned computational
allocation and the effect of error-ranking supervision across
boundary- and bulk-driven systems.

Our main contributions are:
\begin{itemize}
\item \textbf{Coarse-grained token pathway.}
For a mesh containing $N$ nodes, DRAFT learns to aggregate node
representations into $K\ll N$ latent tokens, performs global
self-attention in token space, and routes the resulting information
back to every node.

\item \textbf{Fine-grained sparse pathway.}
DRAFT learns a fixed-budget subset of $M<N$ nodes that receives
additional node-level attention. Selection is optimized end-to-end
through a straight-through estimator and can optionally be guided
by error-ranking supervision, without predefined surfaces,
partitions, or masks. Together, the two pathways have interaction
cost $\mathcal{O}(NK+K^2+M^2)$.

\item \textbf{Cross-domain performance with learned allocation.} Across four benchmarks spanning aerodynamics, semiconductor-device simulation, and biomolecular electrostatics, DRAFT without ranking supervision, our default model, achieves the best reported AirFRANS and CMOS results and the best $R^2$ and Mean Absolute Error (MAE) on SPACIER-M among the considered methods. We report the optional ranking supervision as an analysed extension for every benchmark. It helps when the target metric is local, giving the lowest field-level errors on ShapeNet Car, and not when the target aggregates outputs of different physical relevance or is a signed global sum (Section~\ref{sec:results}). These results are obtained with a common architecture that learns both token assignments and fine-node allocation from data, without dataset-specific refinement regions, geometric partitions, or prescribed attention masks.

\item \textbf{Ablations and measured efficiency.} At a fixed budget, learned selection outperforms random and geometry-based selection, and DRAFT is faster than Transolver and SpiderSolver at every tested mesh size, up to the full AirFRANS mesh (Section~\ref{sec:ablations_cost}).

\end{itemize}

%Our main contributions are:
%\begin{itemize}
%    \item We introduce a dual-scale architecture that combines learned
%    global token communication with sparse node-level attention. All
%    nodes receive globally informed coarse updates, while a
%    sample-dependent subset receives additional fine-grained
%    computation, resulting in an interaction cost of
%    $\mathcal{O}(NK+K^2+M^2)$.

%    \item We learn both soft token routing and fixed-budget node
%    selection end-to-end. The latter uses a straight-through estimator
%    and can optionally be guided by an error-ranking objective, without
%    requiring predefined surfaces, partitions, or attention masks.

    %\item Across four benchmarks, DRAFT achieves the best reported
    %AirFRANS metrics and CMOS results, the lowest field-level errors on
    %ShapeNet Car, and the best $R^2$ and MAE on SPACIER-M among the
    %considered baselines. Analysis of the learned masks further shows
    %that ranking supervision is beneficial only when local ranking
    %targets align with the downstream evaluation quantities.
%\end{itemize}

\section{Related Works}

\paragraph{PDE solution operators on irregular geometries.}
Neural operators have been extensively explored in recent years as a
framework for PDE surrogate modeling, learning mappings between input
conditions and physical solution fields~\citep{neuraloperator}.
However, early spectral formulations primarily target regular
discretizations~\citep{li2021fourierneuraloperatorparametric}.
Surrogate models for irregular geometries have subsequently developed
along two broad directions. Graph-based methods operate directly on
mesh connectivity, preserving the native discretization but relying
predominantly on local message passing~\citep{pfaff2021meshgraphnets,
brandstetter2022message}. Geometry-aware operator methods instead map
irregular inputs to continuous or latent representations through
learned coordinate deformations, graph-to-grid operators, or
coordinate-based neural fields~\citep{geofno,gino,coral,geoca}.
Whereas these approaches primarily address how physical fields are
represented across varying geometries and discretizations, DRAFT
focuses on the complementary problem of distributing computation when
prediction difficulty is spatially non-uniform.

\paragraph{Scalable and adaptive PDE transformers.}
Existing PDE transformers improve scalability and spatial adaptivity
along two complementary directions. One direction compresses mesh
information into a smaller set of latent tokens, enabling efficient
global interactions~\citep{transolver,upt,yang2026simple}; recent
extensions further support industrial-scale meshes through
memory-aware execution or precomputed geometric
decompositions~\citep{zhou2026transolver3scalingtransformersolvers,
pgdno}. A second direction distributes spatial resolution
non-uniformly to emphasize physically informative regions.
SpiderSolver uses boundary-informed spectral
partitions~\citep{qi2026spidersolver}, whereas MeshTok constructs
multiscale tokens over fixed simulation grids, assigning finer tokens
to regions with stronger spatial variations~\citep{zhao2026meshtok}.
DRAFT combines efficient global token reasoning with learned
node-level refinement directly on unstructured meshes: every node
receives a coarse update, while a sample-dependent, fixed-budget subset
receives additional attention. Unlike geometry-prescribed or
grid-based refinement, DRAFT learns both global token assignments and
fine-node selection end-to-end, with the latter optionally guided by
per-node prediction errors.

\section{Methodology}
We consider mesh-based surrogate modeling for steady-state PDEs on
unstructured meshes. Each simulation is represented by $N$ mesh nodes
and a feature matrix
$\mathbf{X}\in\mathbb{R}^{N\times d_{\mathrm{in}}}$, where
$d_{\mathrm{in}}$ is the number of input features per node. These
features encode geometric and physical information, such as spatial
coordinates, surface normals, and boundary indicators. When available,
simulation-level PDE parameters are represented by
$\mathbf{c}\in\mathbb{R}^{d_c}$, where $d_c$ denotes the number of
global conditioning variables.
For each node, the target matrix
$\mathbf{Y}\in\mathbb{R}^{N\times d_{\mathrm{out}}}$ contains
$d_{\mathrm{out}}$ physical quantities, such as velocity, pressure,
electrostatic potential, or carrier densities. We learn a surrogate
$f_{\theta}$, parameterized by trainable weights $\theta$, that produces
the prediction $\widehat{\mathbf{Y}}$:
\begin{equation}
\widehat{\mathbf{Y}}
=
f_{\theta}(\mathbf{X},\mathbf{c}),
\qquad
f_{\theta}:
\mathbb{R}^{N\times d_{\mathrm{in}}}
\times
\mathbb{R}^{d_c}
\rightarrow
\mathbb{R}^{N\times d_{\mathrm{out}}}.
\end{equation}
When global parameters are unavailable, $\mathbf{c}$ is omitted. The
model is trained to approximate $\mathbf{Y}$ across varying geometries,
mesh discretizations, and simulation conditions. Complete forward-pass
pseudo-code is provided in Appendix~\ref{app:implementation}.

\subsection{DRAFT: Dynamic spaRse Attention via node draFTing}
\label{subsubsec:draft}
\begin{figure}[h]
    \centering
    \includegraphics[width=\linewidth]{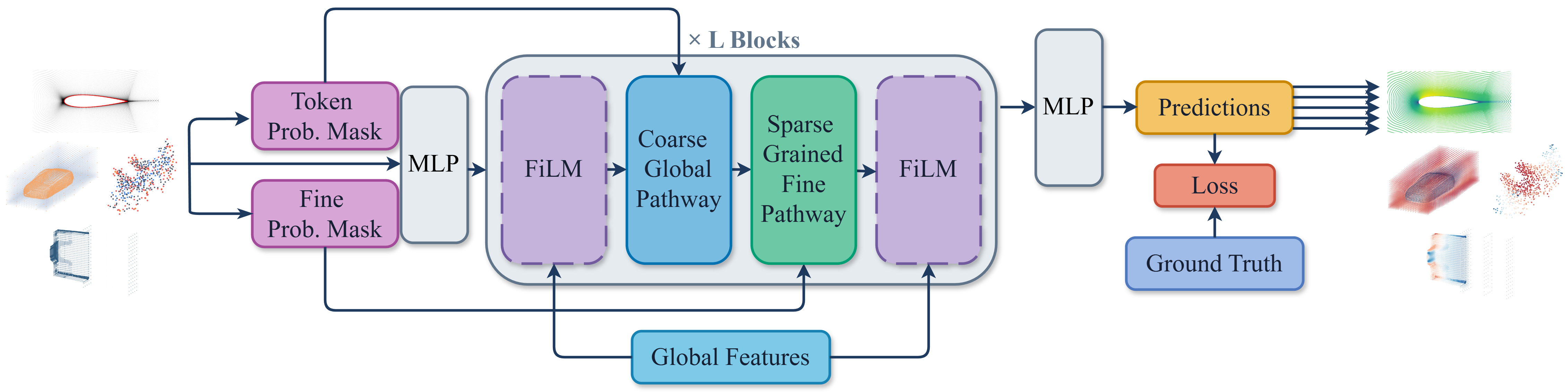}
    \caption{
    Overview of DRAFT. Each block combines global latent-token attention
    with fine-grained attention over a learned, fixed-budget node subset.
    Global PDE parameters are optionally injected through FiLM, and the
    model is trained end-to-end with optional ranking supervision.
    }
    \label{fig:all_arch}
\end{figure}

Our architecture (Figure \ref{fig:all_arch}) consists of a stack of $L$ DRAFT blocks. Input node features $\mathbf{X}\in\mathbb{R}^{N\times d_{\mathrm{in}}}$ are projected by a multilayer perceptron (MLP) encoder into hidden representations $\mathbf{H}^{(0)}\in\mathbb{R}^{N\times h}$. Each block combines dual-scale attention, comprising coarse latent-token attention for global information propagation and fine-grained attention over a learned subset of nodes, with optional FiLM \citep{film, adaln} conditioning on global PDE parameters $\mathbf{c}$.

Given $\mathbf{H}^{(l)}$ representing the hidden representations at the $l$ iteration and global PDE parameters ${\mathbf{c}}$, a DRAFT block applies FiLM-conditioned normalization before the dual-scale attention module and again before a feed-forward MLP that independently transforms each node representation, with residual connections around all three sublayers:
\begin{equation}
\begin{gathered}
\mathbf{H}_{\mathrm{in}}^{(l)}
=
\operatorname{FiLM}
\left(
\mathbf{H}^{(l)} \mid \mathbf{c}
\right),
\\[3pt]
\mathbf{H}'^{(l)}
=
\mathbf{H}^{(l)}
+
\operatorname{DualScaleAttn}
\left(
\mathbf{H}_{\mathrm{in}}^{(l)}
\right),
\\[3pt]
\mathbf{H}^{(l+1)}
=
\mathbf{H}'^{(l)}
+
\operatorname{MLP}
\left(
\operatorname{FiLM}
\left(
\mathbf{H}'^{(l)} \mid \mathbf{c}
\right)
\right).
\end{gathered}
\label{eq:draft_block}
\end{equation}
where $\operatorname{DualScaleAttn}(\mathbf{H}_{\mathrm{in}}^{(l)}) = \mathbf{H}_{\mathrm{in}}^{(l)} + \Delta\mathbf{H}_{\mathrm{coarse}}^{(l)} + \Delta\mathbf{H}_{\mathrm{fine}}^{(l)}$ (Eqs.~\eqref{eq:coarse_pathway}--\eqref{eq:fine_pathway}; Appendix~\ref{app:draft_forward}).
When global PDE parameters are unavailable, FiLM reduces to standard Layer Normalization. The final node representations are mapped to per-node predictions by an output decoder.

\subsubsection{Coarse Global Pathway}
\label{subsec:coarseatt}

The coarse pathway enables global information exchange by compressing
the $N$ node representations into $K\ll N$ latent tokens, applying
self-attention in token space, and routing the updated token features
back to the nodes.

\begin{figure}[h]
    \centering
    \includegraphics[width=0.82\linewidth]{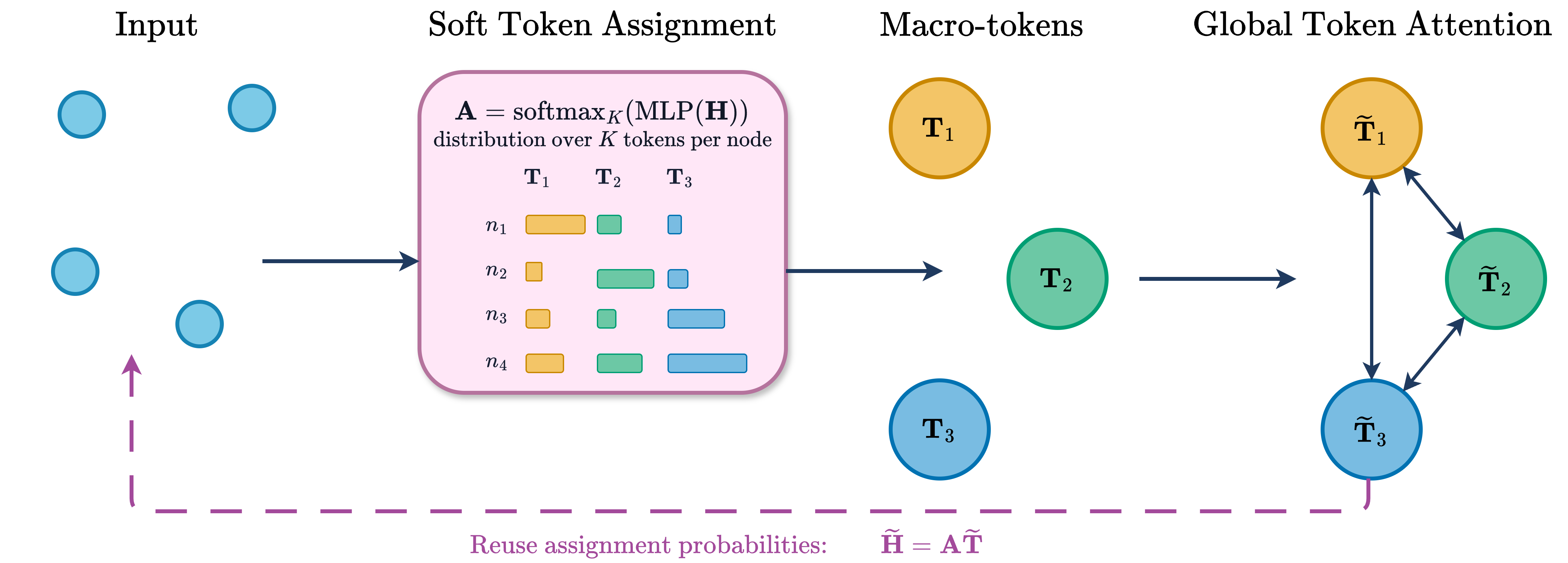}
    \caption{
    Coarse global pathway. Nodes are softly aggregated into latent
    tokens, globally updated in token space, and routed back using the
    same assignment probabilities.
    }
    \label{fig:coarse_attention}
\end{figure}

The shared assignment matrix $\mathbf{A}$ is computed from the initial node
representations:
\begin{equation}
\mathbf{A}
=
\operatorname{softmax}_{K}
\left(
    \operatorname{MLP}_{\mathrm{assign}}
    (\mathbf{H}^{(0)})
\right)
\in\mathbb{R}^{N\times K},
\label{eq:token_assignment}
\end{equation}
where each row defines a probability distribution over the $K$ tokens.
Matrix $\mathbf{A}$ is computed once and reused across all DRAFT
blocks.

%At block $\ell$, the conditioned node representations
%$\widehat{\mathbf{H}}^{(\ell)}\in\mathbb{R}^{N\times d}$ are
%aggregated into the token matrix
%$\mathbf{T}^{(\ell)}\in\mathbb{R}^{K\times d}$, globally updated, and
%routed back to the nodes. Each row of $\mathbf{T}^{(\ell)}$ represents
%one $d$-dimensional latent token obtained as a normalized weighted
%average of the node representations.
At block $\ell$, the FiLM-normalized node representations $\mathbf{H}_{\mathrm{in}}^{(\ell)}\in\mathbb{R}^{N\times h}$ are aggregated
into $\mathbf{T}^{(\ell)}\in\mathbb{R}^{K\times h}$, whose rows are
normalized weighted averages representing the $K$ latent tokens:
Specifically,
\begin{equation}
\begin{aligned}
\mathbf{T}^{(\ell)}
&=
\left(
    \mathbf{A}^{\top}
    \mathbf{H}_{\mathrm{in}}^{(\ell)}
\right)
\oslash
\left(
    \mathbf{A}^{\top}\mathbf{1}_{N}
    +\epsilon
\right),\\
\widetilde{\mathbf{T}}^{(\ell)}
&=
\operatorname{TokenAttention}^{(\ell)}
\left(
    \mathbf{T}^{(\ell)}
\right),\\
\mathbf{H}_{\mathrm{coarse}}^{(\ell)}
&=
\mathbf{H}_{\mathrm{in}}^{(\ell)}
+
\operatorname{MLP}_{\mathrm{coarse}}^{(\ell)}
\left(
    \mathbf{A}\widetilde{\mathbf{T}}^{(\ell)}
\right).
\end{aligned}
\label{eq:coarse_pathway}
\end{equation}
Here, the operator $\oslash$ denotes element-wise division, with the
$K$-dimensional denominator broadcast across the $h$ feature
dimensions and $\epsilon$ ensures numerical stability.
This reduces global interaction complexity from
$\mathcal{O}(N^2)$ to $\mathcal{O}(NK+K^2)$. Detailed tensor operations
and pseudocode are provided in
Appendix~\ref{app:coarse_implementation}.

\subsubsection{Fine-Grained Sparse Pathway}
\label{subsec:fineatt}

The fine pathway complements global token communication by applying
additional attention to a learned, fixed-budget subset of nodes,
concentrating computation in regions insufficiently resolved by the
coarse representation.

\begin{figure}[h]
    \centering
    \includegraphics[width=0.82\linewidth]{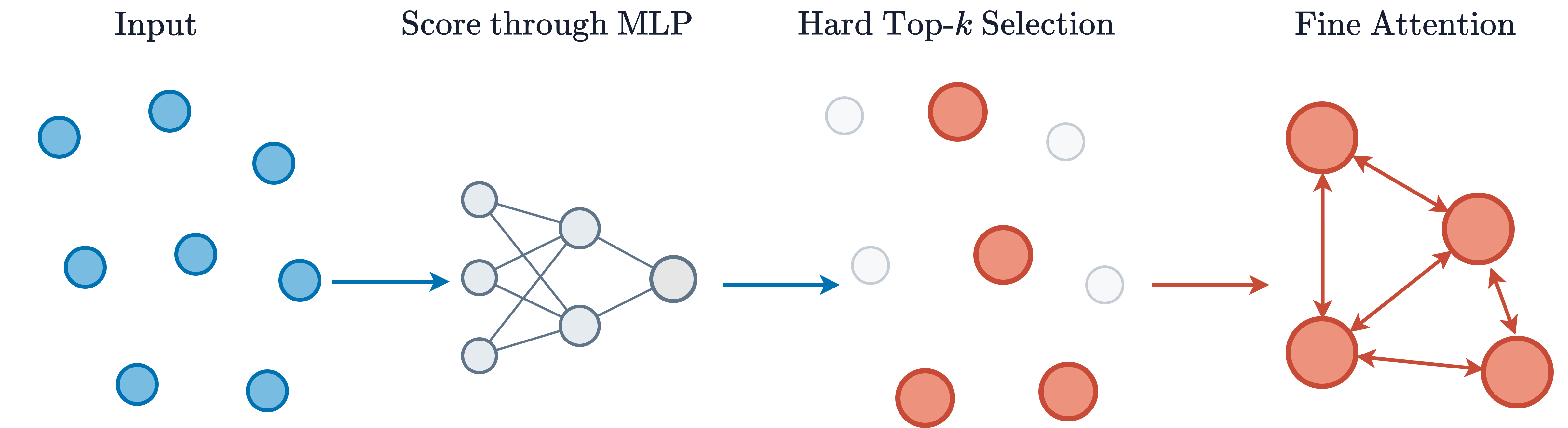}
    \caption{
    Fine-grained sparse pathway. A learned scoring network selects a
    fixed-budget subset of nodes for additional self-attention, using
    hard routing in the forward pass and a straight-through estimator
    during optimization.
    }
    \label{fig:fine_attention}
\end{figure}

Node-importance scores are computed from the initial representations,
and the highest-scoring nodes are selected according to the budget
$b\in[0,1]$:
\begin{equation}
\mathbf{s}
=
\operatorname{MLP}_{\mathrm{score}}
\left(\mathbf{H}^{(0)}\right),
\qquad
M=\max\!\left(1,\left\lfloor bN\right\rfloor\right),
\qquad
\mathcal{I}
=
\operatorname{TopMIndices}(\mathbf{s},M).
\label{eq:fine_selection}
\end{equation}
The resulting selection is reused across all DRAFT blocks. To optimize the discrete routing decision, we use a straight-through estimator (STE) \citep{bengio2013estimating,oord2017neural}, with a sigmoid surrogate for the backward pass:
\begin{equation}
\mathbf{m}
=
\mathbf{m}^{\mathrm{hard}}
+
\sigma(\mathbf{s})
-
\operatorname{sg}\!\left(\sigma(\mathbf{s})\right),
\qquad
m_i^{\mathrm{hard}}=\mathbbm{1}[i\in\mathcal{I}],
\label{eq:fine_ste}
\end{equation}
where $\sigma$ is the element-wise sigmoid function,
$\operatorname{sg}$ denotes the stop-gradient operation, and
$\mathbbm{1}$ is the indicator function. Thus, the forward pass uses
hard top-$M$ routing, while gradients propagate through the sigmoid
surrogate.

At block $\ell$, the selected coarse representations receive an
additional sparse attention update:
\begin{equation}
\begin{aligned}
\Delta\mathbf{H}_{\mathcal{I}}^{(\ell)}
&=
\operatorname{FineAttention}^{(\ell)}
\left(
    \operatorname{Gather}_{\mathcal{I}}
    \left(
        \mathbf{H}_{\mathrm{coarse}}^{(\ell)}
    \right)
\right),\\
\mathbf{H}_{\mathrm{dual}}^{(\ell)}
&=
\mathbf{H}_{\mathrm{coarse}}^{(\ell)}
+
\operatorname{Scatter}_{\mathcal{I}}
\left(
    \mathbf{m}_{\mathcal{I}}
    \odot
    \Delta\mathbf{H}_{\mathcal{I}}^{(\ell)}
\right).
\end{aligned}
\label{eq:fine_pathway}
\end{equation}
Here, $\operatorname{Gather}_{\mathcal I}$ selects the rows indexed by
$\mathcal I$, mapping $\mathbb{R}^{N\times h}$ to
$\mathbb{R}^{M\times h}$. Conversely,
$\operatorname{Scatter}_{\mathcal I}$ maps the resulting updates back
to their original rows in $\mathbb{R}^{N\times h}$, assigning zero
updates outside $\mathcal I$. The symbol $\odot$ denotes element-wise
multiplication. The attention cost is reduced from $\mathcal{O}(N^2)$ to
$\mathcal{O}(M^2)$. For further details consult Appendix~\ref{app:fine_implementation}.

\subsubsection{FiLM Conditioning}
\label{subsec:film}

Global PDE parameters $\mathbf{c}$ condition each DRAFT block through Feature-wise Linear Modulation (FiLM) \citep{film}. The conditioning vector is projected into feature-wise scaling and shifting parameters:
\begin{equation}
\left[
\boldsymbol{\gamma},
\boldsymbol{\beta}
\right]
=
\operatorname{Linear}_{\mathrm{FiLM}}(\mathbf{c})
\in\mathbb{R}^{2h},
\qquad
\boldsymbol{\gamma},\boldsymbol{\beta}\in\mathbb{R}^{h}.
\end{equation}
Given a hidden representation $\mathbf{H}$, the conditioned representation is
\begin{equation}
\operatorname{FiLM}(\mathbf{H}\mid\mathbf{c})
=
\left(1+\boldsymbol{\gamma}\right)
\odot\operatorname{LN}(\mathbf{H})
+
\boldsymbol{\beta},
\end{equation}
where $\operatorname{LN}(\cdot)$ denotes Layer Normalization and $\odot$ denotes element-wise multiplication.

%FiLM is applied twice within each DRAFT block: before the coarse
%pathway and after the fine pathway. The first modulation conditions the
%representations entering the dual-scale update, while the second
%conditions the combined coarse- and fine-pathway output before the
%block-level feed-forward network.
FiLM is applied before the coarse pathway and after the fine pathway,
before the block-level feed-forward network. Its projections are
zero-initialized ($\boldsymbol{\gamma}=\boldsymbol{\beta}=\mathbf{0}$), so the modulation initially reduces to standard Layer Normalization.

\subsubsection{Training Objective}
\label{subsec:loss}

DRAFT is trained with an end-to-end prediction objective, optionally augmented with ranking and regularization terms for the node-scoring mechanism:
\begin{equation}
\mathcal{L}_{\mathrm{total}}
=
\mathcal{L}_{\mathrm{e2e}}
+
\lambda_{\mathrm{rank}}\mathcal{L}_{\mathrm{rank}}
+
\lambda_{\mathrm{reg}}\mathcal{L}_{\mathrm{reg}},
\end{equation}
where $\mathcal{L}_{\mathrm{e2e}}$ is the task-dependent prediction loss and $\lambda_{\mathrm{rank}}$ and $\lambda_{\mathrm{reg}}$ control the auxiliary contributions.

To supervise node selection, we define the detached prediction error of node $i$, computed in normalized output space (Appendix~\ref{ranking_vs_noranking}), as
\begin{equation}
e_i
=
\operatorname{sg}
\left[
\frac{1}{d_{\mathrm{out}}}
\sum_{r=1}^{d_{\mathrm{out}}}
\left(
\widehat{\widetilde{Y}}_{ir}-\widetilde{Y}_{ir}
\right)^2
\right].
\end{equation}
We sample $P$ node-pairs $(a_p,b_p)$, where $a_p$ is a node drawn from the upper $\tau$-quantile of the node-error distribution and $b_p$ is drawn from all nodes. The pairwise hard-margin ranking loss is
\begin{equation}
\mathcal{L}_{\mathrm{rank}}
=
\frac{1}{P}
\sum_{p=1}^{P}
\max\left(
0,\,
\mu
-
\operatorname{sign}
\left(
e_{a_p}-e_{b_p}
\right)
\frac{
s_{a_p}-s_{b_p}
}{
\operatorname{Std}(\mathbf{s})+\epsilon
}
\right),
\label{eq:ranking_loss}
\end{equation}
where $\mathbf{s}\in\mathbb{R}^{N}$ contains the raw importance scores from~\eqref{eq:fine_selection}, $\operatorname{Std}(\mathbf{s})$ denotes their standard deviation over
the $N$ nodes, $\mu$ is the ranking margin. This objective encourages nodes with larger prediction errors to receive higher importance scores.

We additionally use
$\mathcal{L}_{\mathrm{reg}}=\frac{1}{N}\sum_{i=1}^{N}s_i^2$ to discourage
excessively large score magnitudes. The ranking loss guides high-error
nodes into the fixed-budget mask; complete loss and sampling details
are provided in Appendix~\ref{app:ranking_details}.

%Finally, we regularize the score magnitude using
%\begin{equation}
%\mathcal{L}_{\mathrm{reg}}
%=
%\frac{1}{N}
%\sum_{i=1}^{N}s_i^2.
%\end{equation},
%this ensures all nodes have meaningful scores avoiding collapse to a bunch of nodes only.
%The ranking loss encourages high-error nodes to receive
%larger scores and therefore enter the fixed-budget fine mask, while the
%score regularization discourages excessively large score magnitudes.
%The complete loss construction and pair-sampling procedure are provided
%in Appendix~\ref{app:ranking_details}.

\section{Experiments}
\subsection{Dataset}

\paragraph{AirFRANS} AirFRANS~\citep{airfrans} is a 2D external-aerodynamics benchmark based
on steady-state Reynolds-Averaged Navier--Stokes simulations around
airfoils. Each mesh contains approximately $180\text{k}$ nodes; following
prior work~\citep{airfrans,qi2026spidersolver}, we randomly sample
$32\text{k}$ nodes for training and evaluation. DRAFT predicts
velocity field $(v_x,v_y)$, pressure $p$, and turbulent viscosity $\nu_t$, conditioned
on the inlet velocity components. Following
\citet{qi2026spidersolver}, we report volume and surface normalized-field
MSEs (Vol and Surf), relative lift-coefficient error $C_L$, and its
Spearman correlation $\rho_L$.

%Following the evaluation protocol of \cite{qi2026spidersolver}, we report \textbf{Vol} (Mean Sqaured Error (MSE) of normalized field on volume nodes), \textbf{Surf} (MSE of normalized field on surface nodes), \textbf{CL} (mean relative lift coefficient error), and $\rho_L$ (Spearman rank correlation between predicted and ground-truth lift coefficients).

\paragraph{ShapeNet Car} ShapeNet Car~\citep{shapenetcar} is a 3D external-aerodynamics
benchmark over vehicle geometries, simulated at a fixed inlet speed of
$20\,\mathrm{m/s}$. Each mesh contains approximately $32\text{k}$ nodes,
and the targets are velocity field $(v_x,v_y,v_z)$ and pressure $p$. Following
\citet{qi2026spidersolver}, we report relative $\ell_2$ errors on
exterior velocity (Vol) and surface pressure (Surf), relative
drag-coefficient error $C_D$, and its Spearman correlation $\rho_D$.

%Following the benchmark protocol of~\cite{qi2026spidersolver}, we report as metrics the \textbf{Vol} (relative $\ell_2$ error on exterior velocity), \textbf{Surf} (relative $\ell_2$ error on surface pressure), \textbf{CD} (mean relative drag coefficient error), and $\rho_D$ (Spearman rank correlation between predicted and ground-truth drag coefficients).

\paragraph{CMOS Semiconductor Simulations} The CMOS dataset~\citep{kovani2026deep} contains 3D semiconductor-device
simulations governed by the drift--diffusion equations on irregular
meshes with spatially varying donor and acceptor concentrations.
DRAFT predicts electrostatic potential $\varphi$, electron density
$n$, and hole density $p$, conditioned on the drain and gate voltages
$(V_{\mathrm{d}},V_{\mathrm{g}})$. For $\varphi$, we report mean absolute error (MAE), maximum absolute
error (MaxAE), mean relative error (MRE), mean squared error (MSE), and
root mean squared error (RMSE). For $n$ and $p$, we report log-space
mean absolute error (LogMAE), MRE, mean global relative error (MGRE),
and maximum relative error (MaxRE).
%The CMOS dataset \citep{} consists of 3D semiconductor device simulations governed by Drift-Diffusion equations across different applied voltage conditions ~\cite{}.
%The simulation domain is represented by an irregular 3D mesh across which the concentrations of donors and acceptor atoms vary, leading to different electrostatic output behaviors. The prediction targets are the
%electrostatic potential $\varphi$, electron density $n$, and hole
%density $p$. Global PDE conditioning is provided by the drain and gate
%voltages $(V_{\mathrm{d}},V_{\mathrm{g}})$ applied at the device
%contacts.

%For $\varphi$, we report mean absolute error (MAE), maximum absolute
%error (MaxAE), mean relative error (MRE), mean squared error (MSE), and
%root mean squared error (RMSE). For $n$ and $p$, we report log-space
%mean absolute error (LogMAE), MRE, mean global relative error (MGRE),
%and maximum relative error (MaxRE). Lower values are better for all
%metrics.

\paragraph{SPACIER-M} SPACIER-M~\citep{wu2025spacier} contains 1,222 biomolecular systems
governed by the Poisson--Boltzmann equation, ranging from 268 to more
than 140,000 atoms~\citep{baker2001,fogolari2002}. Each atom is
described by its coordinates, charge, and elemental identity, and
DRAFT predicts its electrostatic solvation potential.%SPACIER-M \citep{wu2025spacier} is a large-scale biomolecular electrostatics dataset based on the Poisson-Boltzmann equation \citep{baker2001, fogolari2002}. The dataset contains 1222 biomolecular systems, with sizes ranging from 268 to more than 140000 atoms.
%Each molecular system is represented as a set of atoms characterized by their three-dimensional coordinates, atomic charges, and elemental identities. The model predicts the atomic electrostatic solvation potentials as in \cite{wu2025spacier}
%, from which the electrostatic solvation free energy is computed as
%\begin{equation}
%    \Delta G_{\mathrm{elec}}
%    =
%    \frac{1}{2}
%    \sum_{i=1}^{N}
%    q_i \hat{\phi}_{\mathrm{rxn}}(\mathbf{r}_i).
%    \label{eq:epb}
%\end{equation}

Following \citet{wu2025spacier}, we evaluate the resulting
electrostatic solvation free energy using the coefficient of
determination ($R^2$), mean absolute error (MAE), and mean absolute
percentage error (MAPE). Higher $R^2$ is better, whereas lower MAE and
MAPE are better.

%We evaluate the model on the resulting electrostatic solvation free energy using the coefficient of determination ($R^2$), mean absolute error (MAE), and mean absolute percentage error (MAPE), following the SPACIER benchmark protocol \citep{wu2025spacier}.

\section{Results}
\label{sec:results}
We evaluate DRAFT on four benchmarks covering different
geometries, discretizations, dimensionalities, and governing physical
processes: AirFRANS \citep{airfrans}, ShapeNet Car
\citep{shapenetcar}, CMOS semiconductor simulations, and SPACIER-M
\citep{wu2025spacier}. 

\begin{figure*}[t]
    \centering
    \includegraphics[width=0.93\textwidth]{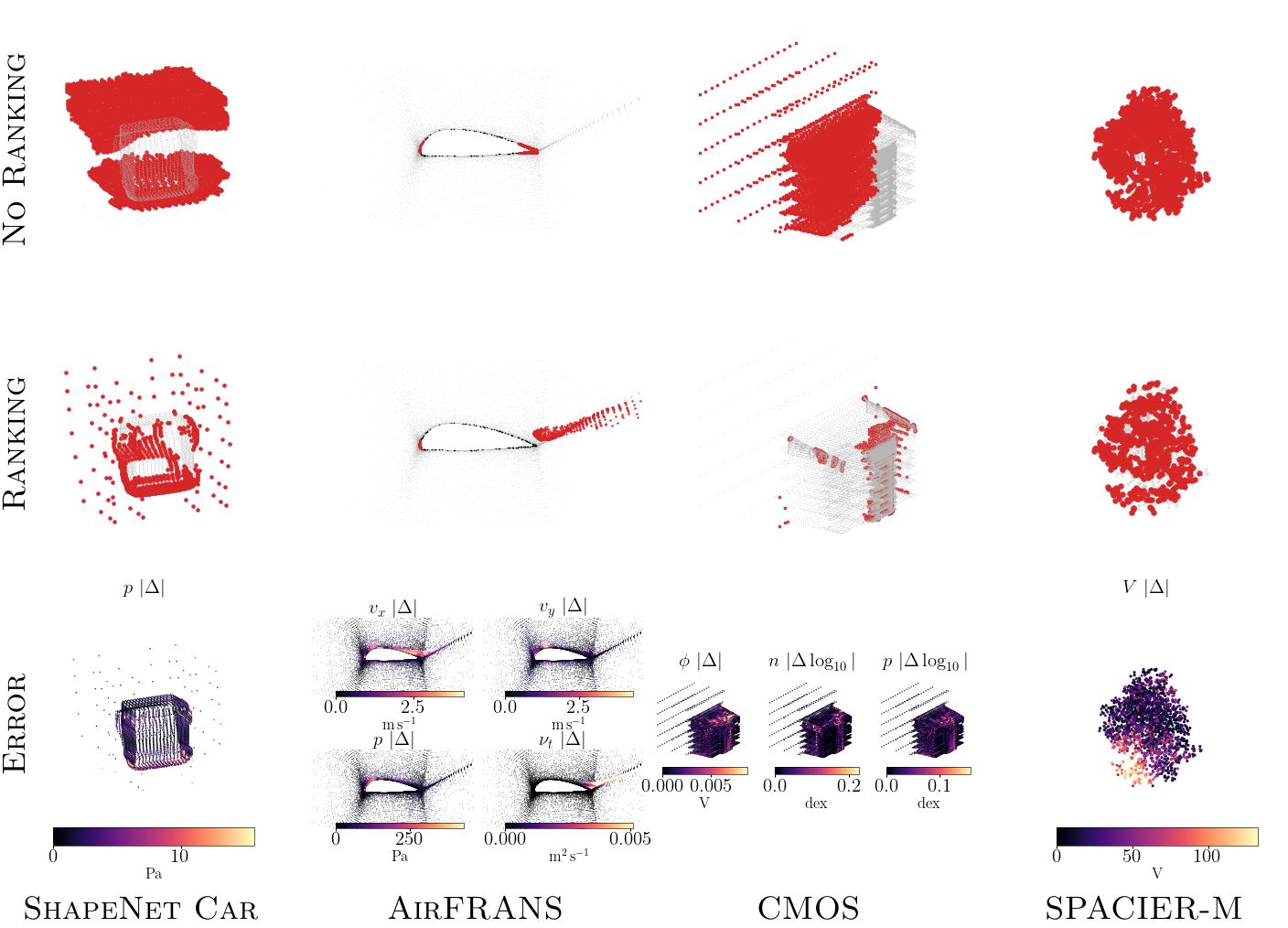}
    \caption{
    Fine-grained allocation across the four benchmarks. Rows show DRAFT
    without ranking supervision, with ranking supervision, and post-hoc
    error maps. Low-opacity and highlighted points denote unselected and
    selected nodes, respectively. Masks are inferred from the input and
    reused across blocks; errors are unavailable at inference time.
    }
    \label{fig:fine_mask_all_datasets}
\end{figure*}

\begin{figure*}[t]
    \centering
    \includegraphics[width=\textwidth]{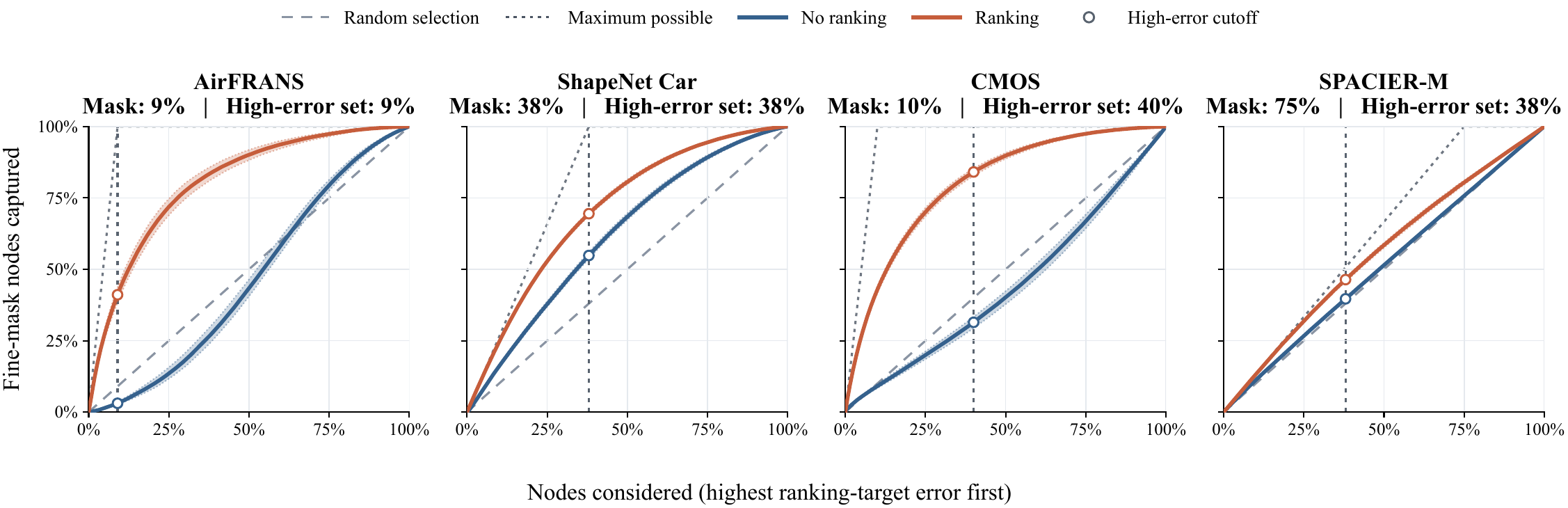}
    \caption{
    Alignment between the fine mask and ranking target. Curves show the
    fraction of selected nodes recovered when inspecting nodes by
    decreasing target error. The dashed diagonal denotes random selection,
    the dotted curve the budget-constrained maximum, and markers the
    high-error cutoff. Shading shows 95\% bootstrap confidence intervals;
    definitions are provided in Appendix~\ref{ranking_vs_noranking}.
    }
    \label{fig:ranking_alignment_all_datasets}
\end{figure*}

For each benchmark, we report DRAFT with and without ranking
supervision. Figure~\ref{fig:fine_mask_all_datasets} shows where the
two variants allocate fine-grained computation, while
Figure~\ref{fig:ranking_alignment_all_datasets} quantifies the
alignment between the selected nodes and the corresponding ranking
targets. Complete definitions, sample-level statistics, and additional
discussion are provided in Appendix~\ref{ranking_vs_noranking}.

\paragraph{AirFRANS.}
Table~\ref{tab:airfrans_results} reports results on the AirFRANS
benchmark. Both DRAFT variants outperform Transolver and SpiderSolver
across all reported metrics, with DRAFT without ranking supervision
achieving the strongest overall performance. Compared with
SpiderSolver \citep{qi2026spidersolver}, it reduces the Vol, Surf, and
$C_L$ errors by approximately $88.2\%$, $72.1\%$, and $77.2\%$,
respectively, while increasing the Spearman correlation $\rho_L$ from
$0.9988$ to $0.9998$.

\begin{table}[t]
\centering
\caption{
Comparison on AirFRANS. Lower is better for Vol, Surf, and $C_L$;
higher is better for $\rho_L$.
}
\label{tab:airfrans_results}
\begin{tabular}{lcccc}
\toprule
\textbf{Method}
& \textbf{Vol} $\downarrow$
& \textbf{Surf} $\downarrow$
& $\mathbf{C_L} \downarrow$
& $\boldsymbol{\rho_L} \uparrow$ \\
\midrule
Transolver \citep{transolver}
& 0.0025 & 0.0080 & 0.1026 & 0.9977 \\
SpiderSolver \citep{qi2026spidersolver}
& 0.0017 & 0.0043 & 0.0741 & 0.9988 \\
DRAFT (no ranking loss) \textbf{(ours)}
& \textbf{0.0002}
& \textbf{0.0012}
& \textbf{0.0169}
& \textbf{0.9998} \\
DRAFT (ranking loss) \textbf{(ours)}
& 0.0004 & 0.0028 & 0.0291 & 0.9997 \\
\bottomrule
\end{tabular}
\end{table}

%The two allocation analyses clarify the difference between the DRAFT
%variants. Figure~\ref{fig:ranking_alignment_all_datasets} shows that
%ranking supervision substantially increases alignment with the
%normalized local-error target. However,
%Figure~\ref{fig:fine_mask_all_datasets} shows that it also reallocates
%part of the fixed budget toward downstream wake regions containing
%localized turbulent-viscosity errors. Direct end-to-end optimization
%instead concentrates more computation around the airfoil surface,
%particularly near the leading edge and forebody. Because the ranking objective averages residuals across normalized
%output channels, equally large normalized errors receive comparable
%priority even when their physical scales and downstream relevance
%differ. Consequently, turbulent-viscosity errors in the wake can
%compete with surface-pressure errors for the same fixed budget,
%explaining why stronger alignment with the ranking target does not
%necessarily improve Surf or $C_L$.
Ranking supervision substantially increases alignment with the
normalized local-error target
(Figure~\ref{fig:ranking_alignment_all_datasets}), but shifts part of
the fixed budget from the airfoil surface toward wake regions with
turbulent-viscosity errors
(Figure~\ref{fig:fine_mask_all_datasets}). Because the target averages
errors across normalized output channels, these residuals can compete
with surface-pressure errors despite their different physical and
metric relevance. The more surface-focused no-ranking allocation is
therefore better aligned with Surf and $C_L$, explaining its stronger
performance.

\paragraph{ShapeNet Car.}
Results on ShapeNet Car are reported in
Table~\ref{tab:shapenet_results}. DRAFT with ranking supervision
achieves the best performance on both field-level metrics, Vol and
Surf. Relative to the no-ranking variant, ranking reduces Vol from
$0.0218$ to $0.0172$ and Surf from $0.0889$ to $0.0737$, corresponding
to relative improvements of approximately $21.1\%$ and $17.1\%$,
respectively. SpiderSolver remains stronger on the drag-related metrics
$C_D$ and $\rho_D$.

\begin{table}[t]
\centering
\caption{
Comparison on ShapeNet Car. Lower is better for Vol, Surf, and $C_D$;
higher is better for~$\rho_D$.
}
\label{tab:shapenet_results}
\begin{tabular}{lcccc}
\toprule
\textbf{Method}
& \textbf{Vol} $\downarrow$
& \textbf{Surf} $\downarrow$
& $\mathbf{C_D} \downarrow$
& $\boldsymbol{\rho_D} \uparrow$ \\
\midrule
Transolver \citep{transolver}
& 0.0228 & 0.0793 & 0.0129 & 0.9916 \\
SpiderSolver \citep{qi2026spidersolver}
& 0.0210 & 0.0738 & \textbf{0.0100} & \textbf{0.9928} \\
DRAFT (no ranking loss) \textbf{(ours)}
& 0.0218 & 0.0889 & 0.0151 & 0.9883 \\
DRAFT (ranking loss) \textbf{(ours)}
& \textbf{0.0172}
& \textbf{0.0737}
& 0.0123
& 0.9917 \\
\bottomrule
\end{tabular}
\end{table}

%In contrast to AirFRANS, the stronger alignment induced by ranking
%supervision is beneficial on ShapeNet Car.
%Figure~\ref{fig:ranking_alignment_all_datasets} shows that ranking
%increases the concentration of selected nodes within high-error
%regions, while Figure~\ref{fig:fine_mask_all_datasets} shows that these
%nodes lie predominantly on the vehicle surface and overlap with
%pressure-critical regions. Here, the local ranking target is therefore
%well aligned with the Surf metric.
Ranking supervision concentrates selected nodes within high-error,
pressure-critical surface regions
(Figures~\ref{fig:ranking_alignment_all_datasets}
and~\ref{fig:fine_mask_all_datasets}), aligning the allocation with
the Surf metric.
Unlike SpiderSolver \citep{qi2026spidersolver}, this surface-focused allocation is learned
without prescribing surface or near-surface regions and without an
additional surface-pressure loss.

\paragraph{CMOS Semiconductor Simulations.}
Table~\ref{tab:cmos_results} shows that both DRAFT variants outperform
the attention-based baselines across electrostatic potential, electron
density, and hole density prediction. DRAFT without ranking supervision
achieves the best value for every reported metric, demonstrating that
the dual-scale architecture effectively captures the coupled
three-dimensional interactions governing semiconductor-device
behaviour.

\begin{table}[t]
\centering
\caption{
CMOS results using mean aggregation. Lower is better. MGRE and MaxRE
denote mean global and maximum relative error, respectively.
}
\label{tab:cmos_results}
\small
\setlength{\tabcolsep}{4pt}
\renewcommand{\arraystretch}{1.05}

\begin{tabular}{llccccc}
\toprule
\textbf{Output}
& \textbf{Method}
& \textbf{MAE} $\downarrow$
& \textbf{MaxAE} $\downarrow$
& \textbf{MRE} $\downarrow$
& \textbf{MSE} $\downarrow$
& \textbf{RMSE} $\downarrow$ \\
\midrule

\multirow{4}{*}{$\varphi$}
& MHAT-GNN \citep{samsung2023}
& 0.0058
& 0.0998
& 0.0575
& $8.24{\times}10^{-5}$
& 0.0087 \\
& OHAT Attention v1 \citep{kovani2026deep}
& 0.0044
& 0.0688
& 0.0330
& $4.38{\times}10^{-5}$
& 0.0063 \\
& DRAFT (no ranking loss) \textbf{(ours)}
& \textbf{0.0017}
& \textbf{0.0324}
& \textbf{0.0125}
& $\mathbf{6.50{\times}10^{-6}}$
& \textbf{0.0024} \\
& DRAFT (ranking loss) \textbf{(ours)}
& 0.0022
& 0.0387
& 0.0169
& $1.02{\times}10^{-5}$
& 0.0031 \\

\midrule
\textbf{Output}
& \textbf{Method}
& \textbf{LogMAE} $\downarrow$
& \textbf{MRE} $\downarrow$
& \textbf{MGRE} $\downarrow$
& \textbf{MaxRE} $\downarrow$
& \\
\midrule

\multirow{4}{*}{$n$}
& MHAT-GNN \citep{samsung2023}
& 0.0843
& 0.2235
& 0.0080
& 65.7600
& \\
& OHAT Attention v1 \citep{kovani2026deep}
& 0.0738
& 0.1936
& 0.0068
& 95.4300
& \\
& DRAFT (no ranking loss) \textbf{(ours)}
& \textbf{0.0278}
& \textbf{0.0653}
& \textbf{0.0021}
& \textbf{6.5534}
& \\
& DRAFT (ranking loss) \textbf{(ours)}
& 0.0356
& 0.0840
& 0.0026
& 7.0890
& \\

\midrule

\multirow{4}{*}{$p$}
& MHAT-GNN \citep{samsung2023}
& 0.0840
& 0.2099
& 0.0004
& 45.0900
& \\
& OHAT Attention v1 \citep{kovani2026deep}
& 0.0708
& 0.1723
& 0.0003
& 10.6600
& \\
& DRAFT (no ranking loss) \textbf{(ours)}
& \textbf{0.0281}
& \textbf{0.0660}
& \textbf{0.0001}
& \textbf{2.7362}
& \\
& DRAFT (ranking loss) \textbf{(ours)}
& 0.0353
& 0.0832
& 0.0002
& 3.2610
& \\

\bottomrule
\end{tabular}
\end{table}
%Figure~\ref{fig:fine_mask_all_datasets} shows that the no-ranking
%variant distributes fine-grained computation across a broader portion
%of the device volume and multiple interface-adjacent regions, whereas
%ranking supervision concentrates the same fixed budget on a smaller
%collection of locally difficult regions.
%Figure~\ref{fig:ranking_alignment_all_datasets} quantifies the
%relationship between this redistribution and the aggregated local
%ranking target. However, this target averages normalized node-wise
%errors across $\varphi$, $n$, and $p$, although these quantities have
%different transformations, physical roles, and evaluation metrics.
%Consequently, increased prioritization of locally difficult nodes need
%not produce the allocation that jointly minimizes all reported CMOS
%errors.
The no-ranking variant distributes fine-grained computation across the
device volume and interface-adjacent regions, whereas ranking
concentrates the same budget on fewer locally difficult nodes
(Figures~\ref{fig:fine_mask_all_datasets}
and~\ref{fig:ranking_alignment_all_datasets}). Since its target
aggregates normalized errors across differently transformed outputs,
this concentration does not necessarily preserve their relative
physical and metric importance, consistent with the higher errors of
the ranking variant.

\paragraph{SPACIER-M.}
%Following \citet{wu2025spacier}, DRAFT is trained with a prediction objective
%weighted by absolute atomic charge, thereby assigning greater
%importance to atoms with larger electrostatic contributions.

%Unlike the graph-based baseline, DRAFT does not perform message passing
%or explicitly process molecular edges. To retain information about the
%local atomic environment, we construct $15\,\text{\AA}$ neighbourhoods
%during preprocessing, following the best-performing cutoff in
%\citet[Figure~3b]{wu2025spacier}, and summarize neighbouring charges
%and relative positions using their minimum, maximum, mean, and standard
%deviation.
Table~\ref{tab:spacier_results} reports results on SPACIER-M. Following \citet{wu2025spacier}, DRAFT uses an absolute-charge-weighted
prediction objective. Although it does not perform message passing, we
retain local-environment information by summarizing
$15\,\text{\AA}$ neighbourhoods as fixed node features during
preprocessing (using their minimum, maximum, mean, and standard
deviation), using the best-performing cutoff from
\citet[Figure~3b]{wu2025spacier}.
DRAFT therefore obtains local
environment information without storing or traversing the
corresponding edges during training or inference.

\begin{table}[t]
\centering
\caption{
Comparison on SPACIER-M. Higher is better for $R^2$; lower is better
for MAE and MAPE.
}
\label{tab:spacier_results}
\begin{tabular}{lccc}
\toprule
\textbf{Method}
& $\mathbf{R^2} \uparrow$
& \textbf{MAE} $\downarrow$
& \textbf{MAPE} $\downarrow$ \\
\midrule
PB-U-Net \citep{wu2025spacier}
& 0.931 & 481.947 & 10.268 \\
PB-FNO \citep{wu2025spacier}
& 0.939 & 513.808 & 11.649 \\
PB-GNN \citep{wu2025spacier}
& 0.995 & 151.540 & \textbf{3.822} \\
DRAFT (no ranking loss) \textbf{(ours)}
& \textbf{0.998} & \textbf{137.768} & 5.437 \\
DRAFT (ranking loss) \textbf{(ours)}
& 0.995 & 203.710 & 7.080 \\
\bottomrule
\end{tabular}
\end{table}

%Despite the absence of message passing,
DRAFT without ranking supervision achieves the best $R^2$ and MAE among the considered methods while remaining competitive in MAPE.
Figure~\ref{fig:ranking_alignment_all_datasets} shows only a limited
difference between the ranking and no-ranking allocations on
SPACIER-M. One contributing factor is the large fine-attention budget, which already covers approximately $75\%$ of the atoms and therefore
limits how strongly the selected set can be concentrated within the
$38\%$ high-error subset (see Appendix \ref{ranking_vs_noranking}).
This budget was selected empirically: with an otherwise identical
configuration, budgets of $10\%$ and $35\%$ reduce accuracy
(Appendix~\ref{app:budget}). This is consistent with a target that is
a signed global sum of long-range contributions over all atoms. %Moreover, the ranking target is a local
%absolute-charge-weighted squared potential residual, whereas the
%evaluated solvation free energy is a signed global sum over atomic
%potentials (Eq.~\ref{eq:epb}). Local residual magnitudes therefore do
%not capture the signs and possible cancellation of individual atomic
%contributions to the final energy, helping explain why ranking
%supervision does not improve the benchmark metrics.
More importantly,
the ranking target is a local absolute-charge-weighted residual,
whereas solvation energy is a signed global sum
\citep{wu2025spacier}. Local magnitudes do not represent the signs and
cancellation of atomic contributions, explaining why ranking does not
improve the benchmark metrics.
{\color{blue}
\begin{table}[t]
\centering
\small
\caption{
Component ablation on AirFRANS (no ranking loss, $b=0.09$).
}
\label{tab:ablation}
\begin{tabular}{lcccc}
\toprule
\textbf{Variant}
& \textbf{Vol} $\downarrow$
& \textbf{Surf} $\downarrow$
& $\mathbf{C_L} \downarrow$
& $\boldsymbol{\rho_L} \uparrow$ \\
\midrule
Transolver \citep{transolver} & 0.0025 & 0.0080 & 0.1026 & 0.9977 \\
SpiderSolver \citep{qi2026spidersolver} & 0.0017 & 0.0043 & 0.0741 & 0.9988 \\
\midrule
DRAFT, coarse only (no fine pathway) & 0.0002 & 0.0019 & 0.0196 & 0.9998 \\
DRAFT, random fine selection & 0.0002 & 0.0013 & 0.0213 & 0.9998 \\
DRAFT, geometric fine selection & 0.0005 & 0.0021 & 0.0331 & 0.9994 \\
DRAFT, without FiLM & 0.0004 & 0.0036 & 0.0302 & 0.9996 \\
\textbf{DRAFT (full)}
& \textbf{0.0002} & \textbf{0.0012} & \textbf{0.0169} & \textbf{0.9998} \\
\bottomrule
\end{tabular}
\end{table}

\begin{table}[t]
\centering
\small
\caption{
Cost on AirFRANS at $32$k nodes and on the full $179$k-node mesh
(one H200, batch size 1). OOM: out of memory.
}
\label{tab:cost}
\setlength{\tabcolsep}{4pt}
\begin{tabular}{lccccccc}
\toprule
& & \multicolumn{2}{c}{\textbf{Train step (ms)} $\downarrow$}
& \multicolumn{2}{c}{\textbf{Inference (ms)} $\downarrow$}
& \multicolumn{2}{c}{\textbf{Train memory (GB)} $\downarrow$} \\
\cmidrule(lr){3-4}\cmidrule(lr){5-6}\cmidrule(lr){7-8}
\textbf{Method} & \textbf{Params} & 32k & 179k & 32k & 179k & 32k & 179k \\
\midrule
Transolver & 3.89M & 57.1 & 312.6 & 20.4 & 110.0 & 3.62 & 19.3 \\
SpiderSolver & 3.99M & 133.2 & OOM & 47.7 & OOM & 11.03 & OOM \\
\textbf{DRAFT} & 4.01M & \textbf{47.1} & \textbf{282.9} & \textbf{15.6} & \textbf{91.7} & 4.13 & 22.1 \\
\bottomrule
\end{tabular}
\end{table}
}
\paragraph{When is ranking supervision beneficial?}
The main limitation of the current ranking objective is that node-wise
errors are computed in normalized space and averaged across outputs.
Equal normalized residuals therefore receive equal priority, even when
their physical magnitudes or downstream relevance differ. On
AirFRANS, for example, turbulent-viscosity errors in the wake can
become comparable to surface-pressure errors after normalization,
despite having a smaller physical influence on Surf and $C_L$; a
related ambiguity arises across the differently transformed CMOS
outputs. This limitation is not inherent to multi-output prediction:
ranking remains applicable when the output channels have comparable
physical relevance.

Once the relative importance of the outputs is preserved, ranking is
most appropriate for local or region-specific objectives, where
difficult nodes identify where refinement is useful, as on ShapeNet
Car. It is less naturally aligned with global quantities determined by distributed, signed, or cancelling contributions, as for the
SPACIER-M solvation energy. Thus, ranking is beneficial when its local target preserves both the cross-output physical hierarchy and the
spatial structure of the downstream metric; otherwise, direct
end-to-end allocation or a metric-aware ranking target is preferable. All the details related to the reproducibility of the experiments are in Table \ref{tab:ranking_allocation_settings} of the Appendix \ref{ranking_vs_noranking}.
\subsection{Ablations and Computational Cost}
\label{sec:ablations_cost}

\paragraph{Component ablation.}
Table~\ref{tab:ablation} ablates each component on AirFRANS ($b=0.09$,
no ranking). Removing the fine pathway increases the Surf and $C_L$
errors by $58\%$ and $16\%$. At the same budget, random selection
increases the $C_L$ error by $26\%$, since it spends most of the budget
in the nearly uniform far field rather than on the surface regions that
drive the lift; a near-wall geometric prior is the worst rule, roughly
doubling it. Hence the gains come from \emph{where} the extra attention
is applied, not from the extra layer itself. Removing FiLM, which
conditions every block on the global flow parameters, is the most
harmful ablation (details in Appendix~\ref{app:ablation_details}).

\paragraph{Computational cost.}
With a comparable number of parameters, DRAFT is the fastest model in
training and inference both at the training resolution and on the full
mesh, where SpiderSolver runs out of memory (Table~\ref{tab:cost}); the
same holds at every intermediate mesh size (Appendix~\ref{app:cost}).
With a fixed ratio $b$, the fine pathway has $\mathcal{O}(b^2N^2)$
compute, but with a small constant ($b^2\approx0.008$ for $b=0.09$), and
fused attention kernels keep its memory linear in $M$, adding less than
$1$\,GB even on the full mesh. Setting an absolute budget
$M\le M_{\max}$ instead makes the total cost linear in $N$.

\paragraph{Budget sensitivity.}
DRAFT is robust to the fine budget: for every $b\in\{0.02,0.05,0.09,0.20,0.40\}$
it outperforms SpiderSolver by $2$--$4\times$ on Surf and $3$--$5\times$
on $C_L$ (Appendix~\ref{app:budget}). Runtime grows mainly above
$b\approx0.2$, and $b=0.09$ offers the best accuracy--cost trade-off. On
SPACIER-M, whose target is a global sum over all atoms, the largest
budget $b=0.75$ is instead the most accurate on all metrics.

\section{Conclusion}
DRAFT combines global latent-token exchange with learned
sparse attention on unstructured meshes. Across four
benchmarks, it performs strongly in both boundary- and
bulk-driven regimes. Ranking supervision improves allocation
when local errors align with downstream objectives.
Overall, DRAFT provides a flexible framework for learning
computational allocation in neural PDE surrogates.

\subsubsection*{Acknowledgments}
We thank Sony Semiconductor Solutions Corporation for simulation support and insightful technical discussions.

\subsection*{AI use statement}
We used LLMs to assist with drafting and revising portions of the manuscript, including improving clarity, readability, and presentation. The authors reviewed and edited the AI-assisted text and checked its consistency with the methods and experimental results reported in the paper. The authors take full responsibility for the final manuscript, including all scientific claims and conclusions.

\subsection*{Ethics statement}
This work investigates surrogate modeling for physical simulations in aerodynamics, semiconductor devices, and biomolecular electrostatics. The reported experiments do not involve human participants or personal data. As with other learned physical surrogates, predictions may be unreliable outside the conditions covered by the evaluation. Applications in safety-critical scientific or engineering workflows therefore require independent validation against appropriate numerical solvers or experimental measurements.

\subsection*{Reproducibility statement}
The architecture and learning objectives are described in Section~\ref{subsubsec:draft}. Appendix~\ref{app:implementation} provides additional implementation details and pseudocode for the complete forward pass and the coarse- and fine-grained attention pathways. Dataset-specific token counts, fine-attention budgets, and ranking-supervision settings are reported in Table~\ref{tab:ranking_allocation_settings}. The experimental section describes the datasets, prediction targets, and evaluation metrics, while Appendix~\ref{ranking_vs_noranking} details the analysis of learned computational allocation.

\bibliography{iclr2027_conference}

@article{li2021fourierneuraloperatorparametric,
  author       = {Zongyi Li and
                  Nikola B. Kovachki and
                  Kamyar Azizzadenesheli and
                  Burigede Liu and
                  Kaushik Bhattacharya and
                  Andrew M. Stuart and
                  Anima Anandkumar},
  title        = {Fourier Neural Operator for Parametric Partial Differential Equations},
  journal      = {CoRR},
  volume       = {abs/2010.08895},
  year         = {2020},
  url          = {https://arxiv.org/abs/2010.08895},
  eprinttype   = {arXiv},
  eprint       = {2010.08895},
  bibsource    = {dblp computer science bibliography, https://dblp.org}
}

@ARTICLE{geofno,
       author = {{Li}, Zongyi and {Zhengyu Huang}, Daniel and {Liu}, Burigede and {Anandkumar}, Anima},
        title = "{Fourier Neural Operator with Learned Deformations for PDEs on General Geometries}",
      journal = {arXiv e-prints},
         year = 2022,
        month = jul,
          eid = {arXiv:2207.05209},
        pages = {arXiv:2207.05209},
          doi = {10.48550/arXiv.2207.05209},
archivePrefix = {arXiv},
       eprint = {2207.05209},
 primaryClass = {cs.LG},
       adsurl = {https://ui.adsabs.harvard.edu/abs/2022arXiv220705209L}
}

@misc{gino,
      title={Geometry-Informed Neural Operator for Large-Scale 3D PDEs}, 
      author={Zongyi Li and Nikola Borislavov Kovachki and Chris Choy and Boyi Li and Jean Kossaifi and Shourya Prakash Otta and Mohammad Amin Nabian and Maximilian Stadler and Christian Hundt and Kamyar Azizzadenesheli and Anima Anandkumar},
      year={2023},
      eprint={2309.00583},
      archivePrefix={arXiv},
      primaryClass={cs.LG},
      url={https://arxiv.org/abs/2309.00583}, 
}

@ARTICLE{samsung2023,
  author={Jang, Wonik and Myung, Sanghoon and Choe, Jae Myung and Kim, Young-Gu and Kim, Dae Sin},
  journal={IEEE Electron Device Letters}, 
  title={{TCAD} Device Simulation with Graph Neural Network},
  year={2023},
  volume={44},
  number={8},
  pages={1368-1371},
  doi={10.1109/LED.2023.3290930}}

@inproceedings{
qi2026spidersolver,
title={{SpiderSolver}: A Geometry-Aware Transformer for Solving {PDE}s on Complex Geometries},
author={Kai Qi and Fan Wang and Zhewen Dong and Jian Sun},
booktitle={The Thirty-ninth Annual Conference on Neural Information Processing Systems},
year={2025},
url={https://openreview.net/forum?id=hWtvsL51hO}
}

@book{zienkiewicz_finite_2005,
  author = {Zienkiewicz, O. C. and Taylor, R. L. and Zhu, J. Z.},
  edition = 6,
  isbn = {0750663200},
  month = may,
  publisher = {Butterworth-Heinemann},
  shorttitle = {The Finite Element Method},
  title = {The Finite Element Method: Its Basis and Fundamentals, Sixth Edition},
  year = 2005
}

@misc{li2020neuraloperatorgraphkernel,
      title={Neural Operator: Graph Kernel Network for Partial Differential Equations}, 
      author={Zongyi Li and Nikola Kovachki and Kamyar Azizzadenesheli and Burigede Liu and Kaushik Bhattacharya and Andrew Stuart and Anima Anandkumar},
      year={2020},
      eprint={2003.03485},
      archivePrefix={arXiv},
      primaryClass={cs.LG},
      url={https://arxiv.org/abs/2003.03485}, 
}

@ARTICLE{neuraloperator,
       author = {{Kovachki}, Nikola and {Li}, Zongyi and {Liu}, Burigede and {Azizzadenesheli}, Kamyar and {Bhattacharya}, Kaushik and {Stuart}, Andrew and {Anandkumar}, Anima},
        title = "{Neural Operator: Learning Maps Between Function Spaces}",
      journal = {arXiv e-prints},
         year = 2021,
        month = aug,
          eid = {arXiv:2108.08481},
        pages = {arXiv:2108.08481},
          doi = {10.48550/arXiv.2108.08481},
archivePrefix = {arXiv},
       eprint = {2108.08481},
 primaryClass = {cs.LG},
       adsurl = {https://ui.adsabs.harvard.edu/abs/2021arXiv210808481K}
}

@ARTICLE{transolver,
       author = {{Wu}, Haixu and {Luo}, Huakun and {Wang}, Haowen and {Wang}, Jianmin and {Long}, Mingsheng},
        title = "{Transolver: A Fast Transformer Solver for PDEs on General Geometries}",
      journal = {arXiv e-prints},
         year = 2024,
        month = feb,
          eid = {arXiv:2402.02366},
        pages = {arXiv:2402.02366},
          doi = {10.48550/arXiv.2402.02366},
archivePrefix = {arXiv},
       eprint = {2402.02366},
 primaryClass = {cs.LG},
       adsurl = {https://ui.adsabs.harvard.edu/abs/2024arXiv240202366W}
}

@misc{upt,
      title={Universal Physics Transformers: A Framework For Efficiently Scaling Neural Operators}, 
      author={Benedikt Alkin and Andreas Fürst and Simon Schmid and Lukas Gruber and Markus Holzleitner and Johannes Brandstetter},
      year={2025},
      eprint={2402.12365},
      archivePrefix={arXiv},
      primaryClass={cs.LG},
      url={https://arxiv.org/abs/2402.12365}, 
}

@misc{
geoca,
title={Geometry-Guided Conditional Adaption for Surrogate Models of Large-Scale 3D {PDE}s on Arbitrary Geometries},
author={Jingyang Deng and Xingjian Li and Haoyi Xiong and Xiaoguang Hu and Jinwen Ma},
year={2024},
url={https://openreview.net/forum?id=EyQO9RPhwN}
}

@inproceedings{
coral,
title={Operator Learning with Neural Fields: Tackling {PDE}s on General Geometries},
author={Louis Serrano and Lise Le Boudec and Armand Kassa{\"\i} Koupa{\"\i} and Thomas X Wang and Yuan Yin and Jean-No{\"e}l Vittaut and Patrick Gallinari},
booktitle={Thirty-seventh Conference on Neural Information Processing Systems},
year={2023},
url={https://openreview.net/forum?id=4jEjq5nhg1}
}

@misc{film,
      title={{FiLM}: Visual Reasoning with a General Conditioning Layer},
      author={Ethan Perez and Florian Strub and Harm de Vries and Vincent Dumoulin and Aaron Courville},
      year={2017},
      eprint={1709.07871},
      archivePrefix={arXiv},
      primaryClass={cs.CV},
      url={https://arxiv.org/abs/1709.07871}, 
}

@misc{adaln,
      title={Scalable Diffusion Models with Transformers}, 
      author={William Peebles and Saining Xie},
      year={2023},
      eprint={2212.09748},
      archivePrefix={arXiv},
      primaryClass={cs.CV},
      url={https://arxiv.org/abs/2212.09748}, 
}

@misc{shapenetcar,
      title={{ShapeNet}: An Information-Rich {3D} Model Repository},
      author={Angel X. Chang and Thomas Funkhouser and Leonidas Guibas and Pat Hanrahan and Qixing Huang and Zimo Li and Silvio Savarese and Manolis Savva and Shuran Song and Hao Su and Jianxiong Xiao and Li Yi and Fisher Yu},
      year={2015},
      eprint={1512.03012},
      archivePrefix={arXiv},
      primaryClass={cs.GR},
      url={https://arxiv.org/abs/1512.03012}, 
}

@misc{airfrans,
      title={{AirfRANS}: High Fidelity Computational Fluid Dynamics Dataset for Approximating {Reynolds-Averaged Navier-Stokes} Solutions},
      author={Florent Bonnet and Ahmed Jocelyn Mazari and Paola Cinnella and Patrick Gallinari},
      year={2023},
      eprint={2212.07564},
      archivePrefix={arXiv},
      primaryClass={cs.LG},
      url={https://arxiv.org/abs/2212.07564}, 
}

@inproceedings{wu2025spacier,
  title     = {{SPACIER}: A Dataset for Modeling Electrostatic {Poisson-Boltzmann} Atomic Solvation Potentials},
  author    = {Wu, Yongxian and Luo, Ray},
  booktitle = {Machine Learning and the Physical Sciences Workshop at NeurIPS},
  year      = {2025}
}

@article{baker2001,
author = {Baker, Nathan and Sept, David and Joseph, Simpson and Holst, Michael and McCammon, J.},
year = {2001},
month = {08},
pages = {10037-10041},
title = {Electrostatics of nanosystems: Application to microtubules and the ribosome},
volume = {98},
journal = {Proceedings of the National Academy of Sciences},
doi = {10.1073/pnas.181342398}
}

@article{fogolari2002,
author = {Fogolari, Federico and Brigo, Alessandro and Molinari, Henriette},
year = {2002},
month = {12},
pages = {377-392},
title = {The {Poisson-Boltzmann} equation for biomolecular electrostatics: a tool for structural biology},
volume = {15},
journal = {Journal of Molecular Recognition},
doi = {10.1002/jmr.577}
}

@misc{zhou2026transolver3scalingtransformersolvers,
      title={Transolver-3: Scaling Up Transformer Solvers to Industrial-Scale Geometries}, 
      author={Hang Zhou and Haixu Wu and Haonan Shangguan and Yuezhou Ma and Huikun Weng and Jianmin Wang and Mingsheng Long},
      year={2026},
      eprint={2602.04940},
      archivePrefix={arXiv},
      primaryClass={cs.LG},
      url={https://arxiv.org/abs/2602.04940}, 
}

@inproceedings{pfaff2021meshgraphnets,
    title     = {Learning Mesh-Based Simulation with Graph Networks},
    author    = {Pfaff, Tobias and Fortunato, Meire and
                 Sanchez-Gonzalez, Alvaro and Battaglia, Peter W.},
    booktitle = {International Conference on Learning Representations},
    year      = {2021}
}

@inproceedings{brandstetter2022message,
    title     = {Message Passing Neural PDE Solvers},
    author    = {Brandstetter, Johannes and Worrall, Daniel E. and
                 Welling, Max},
    booktitle = {International Conference on Learning Representations},
    year      = {2022}
}

@inproceedings{
zhao2026meshtok,
title={{MeshTok}: Efficient Multi-Scale Tokenization for Scalable {PDE} Transformers},
author={Yanshun Zhao and Xiaoyu Peng and Jiamin Jiang and Congcong Zhu and Jingrun Chen},
booktitle={Forty-third International Conference on Machine Learning},
year={2026},
url={https://openreview.net/forum?id=I8QGwNBO4T}
}

@inproceedings{
pgdno,
title={{PGD}-{NO}: A Neural Operator with Precomputed Geometry Decomposition for 3D Million-Scale Physics Simulations},
author={Weiheng Zhong and Jing Bi and Victor Oancea and Hadi Meidani},
booktitle={Forty-third International Conference on Machine Learning},
year={2026},
url={https://openreview.net/forum?id=h5vFCxA37Y}
}

@inproceedings{
yang2026simple,
title={Simple yet Effective: Low-Rank Spatial Attention for Neural Operators},
author={Zherui Yang and Haiyang Xin and Tao Du and Ligang Liu},
booktitle={Forty-third International Conference on Machine Learning},
year={2026},
url={https://openreview.net/forum?id=PhSw9Xhw6e}
}

@inproceedings{kovani2026deep,
  author    = {Kovani, Konstantina and Chiaravalli, Greta and Di Stefano, Francesco
               and Dyrek, Michal and Kwak, Semin and Arza, Vamsi Spandan
               and Hachiya, Ryota and Cho, Yonggwi and Minari, Hideki
               and Komachi, Jun and Yamakawa, Shinya and Servadei, Lorenzo},
  title     = {A Deep Learning Framework for Fast, Unified Process and Device {TCAD} Simulation},
  booktitle = {2026 International Conference on Simulation of Semiconductor Processes and Devices (SISPAD)},
  year      = {2026},
  address   = {Kumamoto, Japan},
  month     = sep,
  note      = {To appear},
  url       = {https://pub.confit.atlas.jp/en/event/sispad2026/presentation/Session_11-04}
}

@misc{bengio2013estimating,
      title={Estimating or Propagating Gradients Through Stochastic Neurons for Conditional Computation}, 
      author={Yoshua Bengio and Nicholas Léonard and Aaron Courville},
      year={2013},
      eprint={1308.3432},
      archivePrefix={arXiv},
      primaryClass={cs.LG},
      url={https://arxiv.org/abs/1308.3432}, 
}

@inproceedings{oord2017neural,
  title={Neural Discrete Representation Learning},
  author={van den Oord, Aaron and Vinyals, Oriol and Kavukcuoglu, Koray},
  booktitle={Advances in Neural Information Processing Systems},
  volume={30},
  year={2017}
}
\bibliographystyle{iclr2027_conference}

\appendix
\section{Detailed Architecture and Implementation}
\label{app:implementation}

This appendix provides additional architectural and implementation
details for DRAFT. We first describe the complete forward pass and then
detail the coarse-grained token pathway and the fine-grained sparse
pathway. Additional details of the ranking objective are provided in
Section~\ref{app:ranking_details}.

\subsection{Overall DRAFT Forward Pass}
\label{app:draft_forward}

The token-assignment matrix $\mathbf{A}$, the node-importance scores
$\mathbf{s}$, and the fine-grained node set $\mathcal{I}$ are computed
from the initial node representations and reused across all $L$ DRAFT
blocks. Each block is conditioned by a FiLM transformation before the
dual-scale update and by a second FiLM transformation after it. The
complete computation is summarized in Algorithm~\ref{alg:draft}.

\begin{algorithm}[H]
\caption{DRAFT forward pass with optional ranking supervision}
\label{alg:draft}
\begin{algorithmic}[1]

\Require Node features
$\mathbf{X}\in\mathbb{R}^{N\times d_{\mathrm{in}}}$,
global parameters $\mathbf{c}$,
number of tokens $K$,
fine-attention budget $b$,
number of blocks $L$,
and targets $\mathbf{Y}$ when training

\Ensure Node-wise predictions
$\widehat{\mathbf{Y}}\in\mathbb{R}^{N\times d_{\mathrm{out}}}$
and optional ranking loss $\mathcal{L}_{\mathrm{rank}}$

\State $\mathbf{H}^{(0)}
    \gets
    \operatorname{Encode}(\mathbf{X})$

\State $\mathbf{S}
    \gets
    \operatorname{MLP}_{\mathrm{assign}}
    (\mathbf{H}^{(0)})$
\Comment{$\mathbf{S}\in\mathbb{R}^{N\times K}$}

\State $\mathbf{A}
    \gets
    \operatorname{softmax}_{K}(\mathbf{S})$
\Comment{Row-wise token probabilities}

\State $\mathbf{s}
    \gets
    \operatorname{MLP}_{\mathrm{score}}
    (\mathbf{H}^{(0)})$
\Comment{$\mathbf{s}\in\mathbb{R}^{N}$}

\State $M
    \gets
    \max\!\left(1,\left\lfloor bN\right\rfloor\right)$

\State $\mathcal{I}
    \gets
    \operatorname{TopMIndices}(\mathbf{s},M)$
\Comment{$|\mathcal{I}|=M$}

\State $m_i^{\mathrm{hard}}
    \gets
    \mathbbm{1}[i\in\mathcal{I}],
    \quad i=1,\ldots,N$

\State $\mathbf{m}^{\mathrm{soft}}
    \gets
    \sigma(\mathbf{s})$

\State $\mathbf{m}
    \gets
    \mathbf{m}^{\mathrm{hard}}
    +
    \mathbf{m}^{\mathrm{soft}}
    -
    \operatorname{sg}
    (\mathbf{m}^{\mathrm{soft}})$
\Comment{Hard forward, soft backward}

\For{$\ell=0,\ldots,L-1$}

    \State $\mathbf{H}_{\mathrm{in}}^{(\ell)}
        \gets
        \operatorname{FiLM}_{\mathrm{pre}}^{(\ell)}
        \left(\mathbf{H}^{(\ell)} \mid \mathbf{c}\right)$

    \State $\mathbf{H}_{\mathrm{coarse}}^{(\ell)}
        \gets
        \operatorname{CoarseBlock}^{(\ell)}
        \left(\mathbf{H}_{\mathrm{in}}^{(\ell)},\mathbf{A}\right)$
    \Comment{Algorithm~\ref{alg:coarse_block}}

    \State $\mathbf{H}_{\mathrm{block}}^{(\ell)}
        \gets
        \operatorname{FineBlock}^{(\ell)}
        \left(\mathbf{H}_{\mathrm{coarse}}^{(\ell)},
              \mathcal{I},\mathbf{m}\right)$
    \Comment{Algorithm~\ref{alg:fine_block}}

    \State $\mathbf{H}'^{(\ell)}
        \gets
        \mathbf{H}^{(\ell)}
        +
        \mathbf{H}_{\mathrm{block}}^{(\ell)}$

    \State $\mathbf{H}^{(\ell+1)}
        \gets
        \mathbf{H}'^{(\ell)}
        +
        \operatorname{MLP}^{(\ell)}
        \left(
            \operatorname{FiLM}_{\mathrm{post}}^{(\ell)}
            \left(\mathbf{H}'^{(\ell)} \mid \mathbf{c}\right)
        \right)$

\EndFor

\State $\widehat{\mathbf{Y}}
    \gets
    \operatorname{Decode}(\mathbf{H}^{(L)})$

\If{ranking supervision is enabled}

    \State $\mathbf{e}
        \gets
        \operatorname{sg}
        \left[
            \operatorname{NodeError}
            (\widehat{\mathbf{Y}},\mathbf{Y})
        \right]$

    \State $\mathcal{L}_{\mathrm{rank}}
        \gets
        \operatorname{PairwiseRankingLoss}
        (\mathbf{s},\mathbf{e})$

    \State \Return
    $\widehat{\mathbf{Y}},\mathcal{L}_{\mathrm{rank}}$

\Else

    \State \Return $\widehat{\mathbf{Y}}$

\EndIf

\end{algorithmic}
\end{algorithm}

Lines 10--11 show that the outer residual connection
$\mathbf{H}'^{(\ell)} \gets \mathbf{H}^{(\ell)} + \mathbf{H}_{\mathrm{block}}^{(\ell)}$
is placed around a quantity, $\mathbf{H}_{\mathrm{block}}^{(\ell)}$,
that itself already carries the FiLM-normalized input
$\mathbf{H}_{\mathrm{in}}^{(\ell)}$ forward through the coarse
pathway's own internal residual connection
(Section~\ref{app:coarse_implementation}, Algorithm~\ref{alg:coarse_block}).
Consequently, both the pre-normalization state $\mathbf{H}^{(\ell)}$ and
its FiLM-normalized counterpart $\mathbf{H}_{\mathrm{in}}^{(\ell)}$
contribute additively to $\mathbf{H}'^{(\ell)}$: the block contains two
nested identity paths across the dual-scale attention stage, one
bypassing it entirely and one carried forward from the coarse
pathway's own residual connection. This is an intentional design
choice rather than a notational inconsistency with
Eq.~\eqref{eq:draft_block}.

\subsection{Coarse-Grained Token Pathway}
\label{app:coarse_implementation}

The coarse pathway performs global information exchange through a fixed
set of $K$ latent tokens. Node representations are first aggregated
into tokens using the soft assignment matrix $\mathbf{A}$. After global
self-attention in token space, the same assignment probabilities are
reused to route the updated token representations back to the nodes.

The assignment softmax is applied independently to every node:
\begin{equation}
A_{ik}
=
\frac{\exp(S_{ik})}
{\sum_{j=1}^{K}\exp(S_{ij})},
\qquad
\sum_{k=1}^{K}A_{ik}=1.
\label{eq:appendix_token_softmax}
\end{equation}
Consequently, each row of $\mathbf{A}$ defines a probability
distribution over the $K$ tokens.

The token-mass vector
\begin{equation}
\mathbf{z}
=
\mathbf{A}^{\top}\mathbf{1}_{N}
+\epsilon
\in\mathbb{R}^{K}
\end{equation}
contains the total soft assignment received by each token. In
Algorithm~\ref{alg:coarse_block}, $\oslash$ denotes division of every
token representation by its corresponding scalar mass, broadcast over
the hidden dimension. The small constant $\epsilon$ prevents numerical
instability when a token receives negligible assignment mass.

The complete coarse-grained operation is reported in
Algorithm~\ref{alg:coarse_block}.

The $k$-th token is
\begin{equation}
\mathbf{T}_{k:}^{(\ell)}
=
\frac{
    \sum_{i=1}^{N}
    A_{ik}\mathbf{H}_{\mathrm{in},i:}^{(\ell)}
}{
    \sum_{i=1}^{N}A_{ik}+\epsilon
}.
\end{equation}
The matrix $\widetilde{\mathbf{T}}^{(\ell)}
\in\mathbb{R}^{K\times h}$ contains the globally updated tokens, while
$\mathbf{A}\widetilde{\mathbf{T}}^{(\ell)}
\in\mathbb{R}^{N\times h}$ routes their information back to the nodes.

\begin{algorithm}[H]
\caption{Coarse-grained token-attention block}
\label{alg:coarse_block}
\begin{algorithmic}[1]

\Require Node representations
$\mathbf{H}\in\mathbb{R}^{N\times h}$,
assignment probabilities
$\mathbf{A}\in\mathbb{R}^{N\times K}$,
block index $\ell$

\Ensure Coarse-updated representations
$\mathbf{H}_{\mathrm{coarse}}\in\mathbb{R}^{N\times h}$

\State $\mathbf{z}
    \gets
    \mathbf{A}^{\top}\mathbf{1}_{N}
    +\epsilon$
\Comment{Soft token masses}

\State $\mathbf{T}
    \gets
    \left(
        \mathbf{A}^{\top}\mathbf{H}
    \right)
    \oslash
    \mathbf{z}$
\Comment{$\mathbf{T}\in\mathbb{R}^{K\times h}$}

\State $\widetilde{\mathbf{T}}
    \gets
    \operatorname{TokenAttention}^{(\ell)}
    (\mathbf{T})$
\Comment{Global interaction among tokens}

\State $\mathbf{R}
    \gets
    \mathbf{A}\widetilde{\mathbf{T}}$
\Comment{$\mathbf{R}\in\mathbb{R}^{N\times h}$}

\State $\Delta\mathbf{H}_{\mathrm{coarse}}
    \gets
    \operatorname{MLP}_{\mathrm{coarse}}^{(\ell)}
    (\mathbf{R})$

\State $\mathbf{H}_{\mathrm{coarse}}
    \gets
    \mathbf{H}
    +
    \Delta\mathbf{H}_{\mathrm{coarse}}$
\Comment{Residual coarse update}

\State \Return $\mathbf{H}_{\mathrm{coarse}}$

\end{algorithmic}
\end{algorithm}

The node-to-token aggregation and token-to-node routing each require
$\mathcal{O}(NK)$ interactions, while self-attention among the $K$
tokens requires $\mathcal{O}(K^2)$. The resulting global interaction
cost is therefore $\mathcal{O}(NK+K^2)$, excluding linear projections.

\subsection{Fine-Grained Sparse Pathway}
\label{app:fine_implementation}

The fine pathway applies node-level self-attention only to the
$M=\max(1,\lfloor bN\rfloor)$ nodes selected by the scoring network.
The hard index set $\mathcal{I}$ determines which node representations
are gathered in the forward pass. The straight-through mask
$\mathbf{m}$ preserves hard routing while providing a differentiable
surrogate for the node-scoring network.

At block $\ell$, the selected coarse representations are gathered into
an $M\times h$ tensor and processed using fine-grained self-attention.
The resulting residual updates are weighted by the restricted
straight-through mask $\mathbf{m}_{\mathcal{I}}$ and scattered back to
their original node positions. All positions outside $\mathcal{I}$ are
assigned zero fine-grained updates.

The complete operation is summarized in
Algorithm~\ref{alg:fine_block}.

\begin{algorithm}[H]
\caption{Fine-grained sparse-attention block}
\label{alg:fine_block}
\begin{algorithmic}[1]

\Require Coarse-updated node representations
$\mathbf{H}_{\mathrm{coarse}}\in\mathbb{R}^{N\times h}$,
selected-node indices
$\mathcal{I}\subseteq\{1,\ldots,N\}$,
straight-through mask
$\mathbf{m}\in\mathbb{R}^{N}$,
block index $\ell$

\Ensure Dual-scale representations
$\mathbf{H}_{\mathrm{block}}\in\mathbb{R}^{N\times h}$

\State $\mathbf{H}_{\mathcal{I}}
    \gets
    \operatorname{Gather}
    \left(
        \mathbf{H}_{\mathrm{coarse}},
        \mathcal{I}
    \right)$
\Comment{$\mathbf{H}_{\mathcal{I}}\in\mathbb{R}^{M\times h}$}

\State $\Delta\mathbf{H}_{\mathcal{I}}
    \gets
    \operatorname{FineAttention}^{(\ell)}
    \left(
        \mathbf{H}_{\mathcal{I}}
    \right)$
\Comment{Residual updates for selected nodes}

\State $\mathbf{m}_{\mathcal{I}}
    \gets
    \operatorname{Gather}
    \left(
        \mathbf{m},
        \mathcal{I}
    \right)$

\State $\Delta\mathbf{H}_{\mathrm{fine}}
    \gets
    \operatorname{Scatter}
    \left(
        \mathbf{m}_{\mathcal{I}}
        \odot
        \Delta\mathbf{H}_{\mathcal{I}},
        \mathcal{I},
        N
    \right)$
\Comment{Zero outside $\mathcal{I}$}

\State $\mathbf{H}_{\mathrm{block}}
    \gets
    \mathbf{H}_{\mathrm{coarse}}
    +
    \Delta\mathbf{H}_{\mathrm{fine}}$

\State \Return $\mathbf{H}_{\mathrm{block}}$

\end{algorithmic}
\end{algorithm}

Since $\mathbf{m}_{\mathcal{I}}=\mathbf{1}$ in the forward pass, the
selected nodes receive the complete fine-grained residual updates.
During backpropagation, gradients with respect to the importance scores
are propagated through the sigmoid component of the straight-through
mask. Nodes outside $\mathcal{I}$ retain only the coarse-pathway output.

Fine-grained self-attention is evaluated over $M$ nodes rather than all
$N$ nodes, reducing the corresponding node-level interaction cost from
$\mathcal{O}(N^2)$ to $\mathcal{O}(M^2)$.

The ranking objective changes only how the node-scoring network is
supervised during training; it does not modify the inference-time
topology. At inference time, both variants compute the importance
scores $\mathbf{s}$ from the input representations, select the
corresponding top-$M$ nodes, and execute the same coarse- and
fine-grained pathways.

\subsection{Ranking-Supervision Details}
\label{app:ranking_details}

The primary end-to-end objective is the mean squared error or a
task-dependent weighted variant. For the standard unweighted case,
\begin{equation}
\mathcal{L}_{\mathrm{e2e}}
=
\frac{1}{N d_{\mathrm{out}}}
\sum_{i=1}^{N}
\sum_{r=1}^{d_{\mathrm{out}}}
\left(
    \widehat{Y}_{ir}-Y_{ir}
\right)^2,
\label{eq:appendix_e2e}
\end{equation}
where $\widehat{\mathbf{Y}}$ and $\mathbf{Y}$ denote the predicted and
ground-truth physical fields, respectively.

For ranking supervision, the detached prediction error associated with
node $i$ is computed in normalized output space. Letting
$\widetilde{Y}_{ir}$ and $\widehat{\widetilde{Y}}_{ir}$ denote the
normalized target and prediction for output channel $r$ of node $i$
(Section~\ref{ranking_vs_noranking}), it is defined as
\begin{equation}
e_i
=
\operatorname{sg}
\left[
\frac{1}{d_{\mathrm{out}}}
\sum_{r=1}^{d_{\mathrm{out}}}
\left(
    \widehat{\widetilde{Y}}_{ir}-\widetilde{Y}_{ir}
\right)^2
\right],
\label{eq:appendix_node_error}
\end{equation}
where $\operatorname{sg}(\cdot)$ prevents gradients from propagating
through the ranking targets.

Hard nodes are identified from the upper tail of the detached node-error
distribution:
\begin{equation}
\mathcal{H}
=
\left\{
i\in\{1,\ldots,N\}
\;\middle|\;
e_i\geq Q_{\tau}(\mathbf{e})
\right\},
\label{eq:appendix_hard_nodes}
\end{equation}
where $Q_{\tau}(\mathbf{e})$ denotes the $\tau$-quantile of the node
errors.

We sample $P$ pairs $(a_p,b_p)$ according to
\begin{equation}
a_p
\sim
\operatorname{Uniform}(\mathcal{H}),
\qquad
b_p
\sim
\operatorname{Uniform}(\{1,\ldots,N\}),
\qquad
p=1,\ldots,P.
\label{eq:appendix_pair_sampling}
\end{equation}
For every sampled pair, we compute the error difference and normalized
score difference:
\begin{equation}
\Delta e_p
=
e_{a_p}-e_{b_p},
\qquad
\Delta\bar{s}_p
=
\frac{
    s_{a_p}-s_{b_p}
}{
    \operatorname{Std}(\mathbf{s})+\epsilon
}.
\label{eq:appendix_pair_differences}
\end{equation}

These quantities are substituted into the pairwise hard-margin
objective in Eq.~\eqref{eq:ranking_loss}. The resulting loss encourages
the scoring network to assign larger importance scores to nodes with
larger detached prediction errors.

Finally, the optional score regularization term is
\begin{equation}
\mathcal{L}_{\mathrm{reg}}
=
\frac{1}{N}
\sum_{i=1}^{N}s_i^2,
\label{eq:appendix_score_regularization}
\end{equation}
which limits the magnitude of the unnormalized importance scores.

\section{Additional Analysis of Ranking-Based Allocation}
\label{ranking_vs_noranking}

This section provides additional details on how ranking supervision
changes the learned fine-grained allocation. The ranking objective
modifies only the supervision of the node-scoring network: within each
dataset, the ranking and no-ranking variants use the same architecture
and fine-attention budget. At inference time, both variants predict the
importance scores from the input representations, select the
corresponding top-$M$ nodes, and execute the same coarse- and
fine-grained pathways. Prediction errors are therefore unavailable
when the masks are constructed.

\subsection{Ranking Targets and Fine-Attention Budgets}

Let $\widetilde{\mathbf{Y}}$ and
$\widehat{\widetilde{\mathbf{Y}}}$ denote the normalized target and
prediction, respectively. For AirFRANS, ShapeNet Car, and CMOS, the
detached node-wise ranking target is
\begin{equation}
e_i
=
\operatorname{sg}
\left[
\frac{1}{d_{\mathrm{out}}}
\sum_{r=1}^{d_{\mathrm{out}}}
\left(
\widehat{\widetilde{Y}}_{ir}
-
\widetilde{Y}_{ir}
\right)^2
\right],
\label{eq:ranking_target_appendix}
\end{equation}
where $\operatorname{sg}(\cdot)$ denotes stop-gradient. For
SPACIER-M, which has a single potential output, the same residual is
weighted by the absolute atomic charge:
\begin{equation}
e_i^{\mathrm{SPACIER}}
=
|q_i|\,
\operatorname{sg}
\left[
\left(
\widehat{\widetilde{Y}}_i
-
\widetilde{Y}_i
\right)^2
\right].
\label{eq:ranking_target_spacier_appendix}
\end{equation}
Here, $\widetilde{Y}_i$ and $\widehat{\widetilde{Y}}_i$ denote the
normalized target and predicted atomic reaction-field potential
$\phi_{\mathrm{rxn}}(\mathbf{r}_i)$, respectively, from which the
electrostatic solvation free energy is computed
(Eq.~\eqref{eq:appendix_solvation_energy}).

The hard-node set used by the pairwise ranking objective is
\begin{equation}
\mathcal{H}
=
\left\{
i
\;\middle|\;
e_i
\geq
Q_{\tau}(\mathbf{e})
\right\},
\end{equation}
where $\tau$ is the dataset-specific error quantile. The corresponding
hard-error fraction is approximately $1-\tau$. Table
\ref{tab:ranking_allocation_settings} summarizes the ranking targets,
fine-attention budgets, and hard-error fractions used in the
experiments.

\begin{table}[t]
\centering
\caption{
Dataset-specific architectural and ranking-allocation settings.
$K$ is the number of coarse tokens, $b$ is the fine-attention budget,
and the high-error set contains approximately the upper
$1-\tau$ fraction of nodes. All ranking variants use $P=2048$ pairs,
margin $\mu=1$, $\lambda_{\mathrm{rank}}=1$, and
$\lambda_{\mathrm{reg}}=10^{-6}$.
}
\label{tab:ranking_allocation_settings}
\small
\setlength{\tabcolsep}{5pt}
\begin{tabular}{lcccl}
\toprule
\textbf{Dataset}
& $\boldsymbol{K}$
& $\boldsymbol{b}$
& $\boldsymbol{\tau}$
& \textbf{Ranking target} \\
\midrule
AirFRANS
& $32$
& $0.09$
& $0.91$
& Normalized multi-output MSE \\
ShapeNet Car
& $72$
& $0.38$
& $0.62$
& Normalized multi-output MSE \\
CMOS
& $72$
& $0.10$
& $0.60$
& Normalized multi-output MSE \\
SPACIER-M
& $128$
& $0.75$
& $0.62$
& Charge-weighted normalized squared error \\
\bottomrule
\end{tabular}
\end{table}

For the no-ranking models, the corresponding error definition is used
only during post-hoc analysis. Applying the same dataset-specific
target to both variants allows their learned masks to be compared
against a common type of signal, while each mask is evaluated using
the residuals produced by its own model.

\subsection{Cumulative-Capture Analysis}

To quantify the relation between fine-mask selection and prediction
error, we use the cumulative-capture curves shown in
Figure~\ref{fig:ranking_alignment_all_datasets}. Let
$\mathcal{I}_v$ denote the node set selected by model variant $v$, and
let
\begin{equation}
b_v
=
\frac{|\mathcal{I}_v|}{N}
\end{equation}
be its fine-attention budget. For a fraction $x\in[0,1]$, let
$\mathcal{E}_v(x)$ contain the $\lfloor xN\rfloor$ nodes with the
largest ranking-target errors produced by the same model. We define
the cumulative capture as
\begin{equation}
C_v(x)
=
\frac{
\left|
\mathcal{I}_v
\cap
\mathcal{E}_v(x)
\right|
}{
|\mathcal{I}_v|
}.
\label{eq:cumulative_capture}
\end{equation}

Thus, $C_v(x)$ measures the fraction of fine-mask nodes encountered
after inspecting the highest-error fraction $x$ of the domain. For a
randomly selected mask,
\begin{equation}
\mathbb{E}
\left[
C_{\mathrm{random}}(x)
\right]
=
x,
\end{equation}
which gives the diagonal baseline in
Figure~\ref{fig:ranking_alignment_all_datasets}. The maximum capture
permitted by a budget $b_v$ is
\begin{equation}
C_{\max}(x)
=
\min
\left(
\frac{x}{b_v},
1
\right).
\label{eq:cumulative_capture_maximum}
\end{equation}

This maximum is dataset dependent because the mask budgets differ.
When $x<b_v$, even a perfectly error-aligned mask cannot be completely
recovered because fewer than $|\mathcal{I}_v|$ nodes have been
inspected. When $x\geq b_v$, complete capture is theoretically
possible.

The vertical line in each panel marks the training-defined hard-error
fraction $1-\tau$. The corresponding marker therefore reports the
fraction of selected fine-mask nodes lying within the hard-error set.
This distinction is particularly important for SPACIER-M, where the
fine mask covers approximately $75\%$ of the nodes but the hard-error
set contains only $38\%$.

Curves are computed independently for each validation sample and then
averaged across paired sample indices shared by the two variants. The
shaded regions denote 95\% bootstrap confidence intervals obtained by
resampling validation samples rather than individual nodes. Each mask
is evaluated against the final residuals produced by its corresponding
model.

These curves measure post-hoc association between selection and
prediction error. They do not estimate the causal reduction in error
that would result from assigning additional computation to an
individual node. In particular, a node may have a large residual
because it is intrinsically difficult even after receiving
fine-grained attention.

\subsection{Dataset-Specific Interpretation}

\paragraph{AirFRANS.}
Ranking supervision produces a substantially stronger concentration of
selected nodes within the high-error portion of the domain
(Figure~\ref{fig:ranking_alignment_all_datasets}). This confirms that
the auxiliary objective successfully aligns the scoring network with
its normalized local-error target. Nevertheless, this stronger
alignment does not improve the AirFRANS benchmark metrics.

The qualitative allocation in
Figure~\ref{fig:fine_mask_all_datasets} explains this difference. The
ranking-based model devotes part of its fixed budget to the downstream
wake, where the post-hoc maps contain localized turbulent-viscosity
errors. The no-ranking model instead concentrates more computation
around the airfoil surface, leading edge, and forebody. Because Surf
and $C_L$ depend more directly on surface and near-surface prediction,
the allocation learned through the end-to-end objective is better
aligned with the reported aerodynamic quantities. The AirFRANS result
therefore distinguishes successful optimization of the ranking target
from successful optimization of the final evaluation metrics.

\paragraph{ShapeNet Car.}
Ranking supervision also increases the concentration of selected nodes
within high-error regions on ShapeNet Car. In this case, however,
Figure~\ref{fig:fine_mask_all_datasets} shows that the selected nodes
are predominantly located on the vehicle surface and overlap with
pressure-critical regions. The ranking target is therefore more closely
aligned with the field-level Surf metric than on AirFRANS.

This alignment is reflected in the improved Vol and Surf results of
the ranking-based model. Importantly, the surface-focused allocation is
learned directly from the training signal: DRAFT does not prescribe a
surface mask or explicitly restrict fine-grained computation to
surface and near-surface nodes.

\paragraph{CMOS Semiconductor Simulations.}
The CMOS panel in
Figure~\ref{fig:ranking_alignment_all_datasets} evaluates a single
shared mask against the ranking target obtained by averaging normalized
errors across electrostatic potential, electron density, and hole
density. Consequently, the curve measures alignment with this aggregate
target rather than with the error of any individual output.

The qualitative maps in Figure~\ref{fig:fine_mask_all_datasets} show
that ranking supervision concentrates the fine budget within a smaller
collection of locally difficult regions, whereas the no-ranking model
maintains broader coverage of the device volume and several
interface-adjacent regions. This distinction is relevant because
$\varphi$, $n$, and $p$ have different physical roles,
transformations, and evaluation metrics. A node can therefore receive
high priority because of one normalized output without producing a
corresponding improvement in the remaining fields. The uniformly
better metrics of the no-ranking variant indicate that alignment with
the aggregate local target is not sufficient to obtain the best joint
allocation for the three CMOS outputs.

\paragraph{SPACIER-M.}
The ranking and no-ranking curves are much closer on SPACIER-M than on
AirFRANS or ShapeNet Car. This comparison must be interpreted together
with the large fine-attention budget. The mask covers approximately
$75\%$ of the atoms, whereas the high-error set contains approximately
$38\%$. At the high-error cutoff, the maximum possible fraction of
selected nodes contained in the hard set is therefore
\begin{equation}
\frac{0.38}{0.75}
\approx
0.51.
\end{equation}
The corresponding random expectation is $0.38$, leaving a substantially
smaller range for enrichment than in datasets with lower fine budgets.
The limited separation between the two curves is therefore not, by
itself, evidence that the mask is uninformative.

A second distinction concerns the downstream quantity. The ranking
target is the magnitude of a local absolute-charge-weighted squared
potential residual, while the benchmark evaluates the electrostatic
solvation free energy
\begin{equation}
\Delta G_{\mathrm{elec}}
=
\frac{1}{2}
\sum_{i=1}^{N}
q_i
\widehat{\phi}_{\mathrm{rxn}}
(\mathbf{r}_i).
\label{eq:appendix_solvation_energy}
\end{equation}
The final energy is a signed global sum, so atomic contributions may
reinforce or cancel one another. Local squared residual magnitudes do
not capture these signs or cancellations. Consequently, greater local
error alignment is not necessarily equivalent to reducing the error of
the global energy functional.

\subsection{Limitations and Future Directions}

The comparison across datasets reveals two limitations of the current
ranking formulation. First, the target is computed in normalized output
space. Normalization prevents variables with larger numerical scales
from dominating the objective, but it removes information about
physical units, downstream sensitivity, and direct contribution to the
reported metrics. The ranking loss therefore identifies nodes with
large normalized residuals rather than nodes with the largest expected
utility from additional computation.

Second, the current scoring network predicts one scalar importance
score per node and produces a single fine mask shared across all output
fields. This assumes that the same spatial allocation is optimal for
every predicted quantity. Such an assumption may be restrictive for
multi-output systems such as AirFRANS and CMOS, where different fields
can exhibit distinct spatial error structures.

Future work could investigate ranking targets computed in physical
space, metric-aware targets weighted by their influence on downstream
quantities, and output-specific scoring heads
$\{\mathbf{s}^{(r)}\}_{r=1}^{d_{\mathrm{out}}}$. The latter would
require a budget-constrained mechanism for combining multiple
field-dependent selections: taking their union may exceed the available
budget, while directly averaging scores may suppress regions that are
important only for a particular output. More generally, future
selection objectives should estimate the expected improvement obtained
by assigning computation to a node, rather than relying exclusively on
its current prediction residual.

\section{Ablations, Budget Sensitivity, and Computational Cost}
\label{app:ablation_details}

This section provides the details of the ablations and cost
measurements summarized in Section~\ref{sec:ablations_cost}.

\subsection{Ablation Variants}

All ablations use AirFRANS with the no-ranking configuration of
Table~\ref{tab:ranking_allocation_settings} ($K=32$, $b=0.09$) and the
same training protocol as DRAFT. Each variant changes a single
component.
\begin{itemize}
\item \textbf{Coarse only.} The fine pathway is removed ($b=0$); every
node receives only the coarse token update.
\item \textbf{Random fine selection.} The scoring network is replaced
by a uniformly random subset of $M=\lfloor bN\rfloor$ nodes, redrawn at
every training step.
\item \textbf{Geometric fine selection.} The fine set is the $M$ nodes
with the smallest signed distance to the airfoil, a hand-crafted
near-wall prior that does not depend on the sample features.
\item \textbf{Without FiLM.} The global flow parameters are not
injected through FiLM; they enter the model only as input node
features.
\end{itemize}
\subsection{Sensitivity to the Fine-Attention Budget}
\label{app:budget}

Table~\ref{tab:budget_airfrans} varies the fine budget $b$ on AirFRANS
(no ranking loss), together with the corresponding cost at $32$k nodes.
Every budget outperforms SpiderSolver on all metrics, by
$2$--$4\times$ on Surf and $3$--$5\times$ on $C_L$. Small budgets add
little cost: memory grows only mildly with $b$, while runtime grows
faster above $b\approx0.2$, as expected from the $\mathcal{O}(M^2)$
term. $b=0.09$ offers the best accuracy--cost trade-off, and up to
$b=0.20$ DRAFT remains faster than Transolver
(Table~\ref{tab:cost}).

\begin{table}[h]
\centering
\small
\setlength{\tabcolsep}{4pt}
\caption{Fine-budget sensitivity on AirFRANS (no ranking loss). Cost
measured at $32$k nodes on a single NVIDIA H200, batch size 1.}
\label{tab:budget_airfrans}
\begin{tabular}{lccccccc}
\toprule
$b$ & \textbf{Vol} $\downarrow$ & \textbf{Surf} $\downarrow$
& $\mathbf{C_L} \downarrow$ & $\boldsymbol{\rho_L} \uparrow$
& \textbf{Train (ms)} & \textbf{Inference (ms)} & \textbf{Train mem. (GB)} \\
\midrule
0 (coarse only) & 0.0002 & 0.0019 & 0.0196 & 0.9998 & 34.4 & 11.1 & 3.98 \\
0.02 & 0.0002 & 0.0018 & 0.0228 & 0.9998 & 43.2 & 14.3 & 4.04 \\
0.05 & 0.0003 & 0.0011 & 0.0271 & 0.9998 & 44.5 & 14.7 & 4.08 \\
\textbf{0.09} & 0.0002 & 0.0012 & 0.0169 & 0.9998 & 47.1 & 15.6 & 4.13 \\
0.20 & 0.0003 & 0.0015 & 0.0222 & 0.9997 & 59.7 & 20.5 & 4.27 \\
0.40 & 0.0003 & 0.0022 & 0.0149 & 0.9998 & 107.5 & 37.6 & 4.52 \\
\bottomrule
\end{tabular}
\end{table}

On SPACIER-M, we trained the ranking variant with smaller budgets and an
otherwise identical configuration (Table~\ref{tab:budget_spacier}).
$b=0.75$ is the best setting on all three metrics. Unlike AirFRANS and
CMOS, whose difficult regions are spatially localized, the solvation
free energy is a signed global sum of long-range Coulombic
contributions over all atoms (Eq.~\ref{eq:appendix_solvation_energy}),
so dense node-level interaction over most atoms is beneficial.

\begin{table}[h]
\centering
\small
\caption{Fine-budget sensitivity on SPACIER-M (ranking loss). The
$b=0.75$ row corresponds to Table~\ref{tab:spacier_results}.}
\label{tab:budget_spacier}
\begin{tabular}{lccc}
\toprule
$b$ & $\mathbf{R^2} \uparrow$ & \textbf{MAE} $\downarrow$ & \textbf{MAPE} $\downarrow$ \\
\midrule
0.10 & 0.993 & 211.25 & 7.51 \\
0.35 & \textbf{0.995} & 213.02 & 7.81 \\
\textbf{0.75} & \textbf{0.995} & \textbf{203.71} & \textbf{7.08} \\
\bottomrule
\end{tabular}
\end{table}

\subsection{Computational Cost}
\label{app:cost}

\paragraph{Setup.}
All models are measured on the same AirFRANS test sample, randomly
subsampled to $N$ nodes ($N=179$k is the full mesh), on a single NVIDIA
H200 (141\,GB) with batch size 1. Weights are randomly initialized,
since the cost does not depend on them. We report the mean over $100$
timed iterations after $20$ warm-up iterations at $32$k nodes, and over $50$ after $10$ for the other mesh sizes. A training step comprises the forward
pass, the backward pass and the optimizer update; peak memory is the
maximum allocated GPU memory. Parameter counts include only the
parameters used in the forward pass.

\paragraph{Scaling with mesh size.}
Table~\ref{tab:scaling} reports the cost for increasing $N$. DRAFT is
the fastest model at every mesh size, in both training and inference.
Its memory grows linearly with $N$ and stays close to Transolver,
whereas SpiderSolver runs out of memory on the full mesh. The
difference between DRAFT and its coarse-only variant isolates the cost
of the fine pathway. With a fixed ratio, $M=\lfloor bN\rfloor$ and this
term grows as $b^2N^2$, but with a small constant ($b^2\approx0.008$ for
$b=0.09$). Because the fine attention uses fused kernels that never
store the $M\times M$ matrix, it adds less than $1$\,GB of memory even
on the full mesh. The fixed ratio is a design choice rather than a
requirement: setting an absolute budget $M\le M_{\max}$ makes the total
cost $\mathcal{O}(NK+K^2+M_{\max}^2)$, i.e., linear in $N$.

\begin{table}[h]
\centering
\small
\caption{Cost as a function of the number of mesh nodes $N$ on
AirFRANS. Single NVIDIA H200 (141\,GB), batch size 1. OOM: out of
memory.}
\label{tab:scaling}
\begin{tabular}{llccccc}
\toprule
& \textbf{Method} & $N=16$k & $32$k & $64$k & $128$k & $179$k (full) \\
\midrule
\multirow{4}{*}{\shortstack[l]{Train step\\(ms) $\downarrow$}}
& Transolver & 30.2 & 57.1 & 107.2 & 205.4 & 312.6 \\
& SpiderSolver & 88.5 & 133.2 & 322.8 & 759.2 & OOM \\
& DRAFT, coarse only & 19.5 & 34.4 & 62.2 & 115.6 & 180.6 \\
& DRAFT ($b=0.09$) & 29.8 & 47.1 & 86.6 & 174.7 & 282.9 \\
\midrule
\multirow{4}{*}{\shortstack[l]{Inference\\(ms) $\downarrow$}}
& Transolver & 10.5 & 20.4 & 39.8 & 77.4 & 110.0 \\
& SpiderSolver & 33.5 & 47.7 & 141.6 & 333.1 & OOM \\
& DRAFT, coarse only & 6.2 & 11.1 & 20.4 & 38.5 & 52.7 \\
& DRAFT ($b=0.09$) & 9.5 & 15.6 & 28.6 & 60.2 & 91.7 \\
\midrule
\multirow{4}{*}{\shortstack[l]{Train memory\\(GB) $\downarrow$}}
& Transolver & 1.89 & 3.62 & 7.07 & 13.92 & 19.29 \\
& SpiderSolver & 4.90 & 11.03 & 28.57 & 86.80 & OOM \\
& DRAFT, coarse only & 2.06 & 3.98 & 7.78 & 15.37 & 21.30 \\
& DRAFT ($b=0.09$) & 2.14 & 4.13 & 8.07 & 15.93 & 22.10 \\
\bottomrule
\end{tabular}
\end{table}

%\section{Fine mask vs No Fine Mask}

\section{Fine-Mask Consistency Across Validation Samples}
\label{app:fine_mask_grids}

Figure~\ref{fig:fine_mask_all_datasets} in the main paper visualizes
the learned allocation for one representative sample from each
benchmark. To assess whether the observed spatial patterns persist
across different geometries and physical configurations, we additionally
visualize the fine masks for the first twelve validation samples of
each dataset and model variant.

\begin{figure*}[p]
    \centering

    \begin{minipage}[t]{0.49\textwidth}
        \centering
        \textbf{No ranking}\\[-0.3em]
        \includegraphics[width=\linewidth]{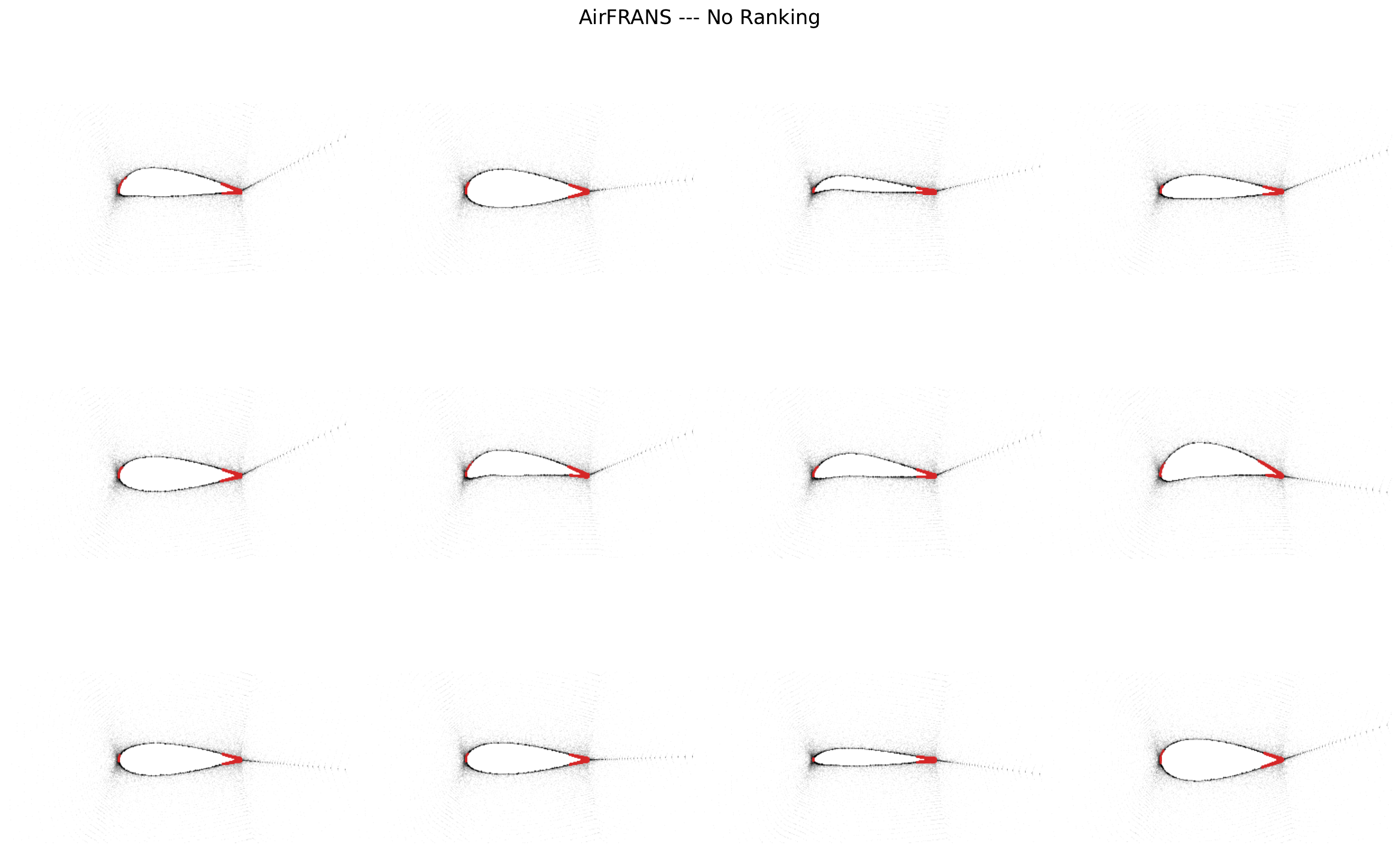}
    \end{minipage}
    \hfill
    \begin{minipage}[t]{0.49\textwidth}
        \centering
        \textbf{Ranking}\\[-0.3em]
        \includegraphics[width=\linewidth]{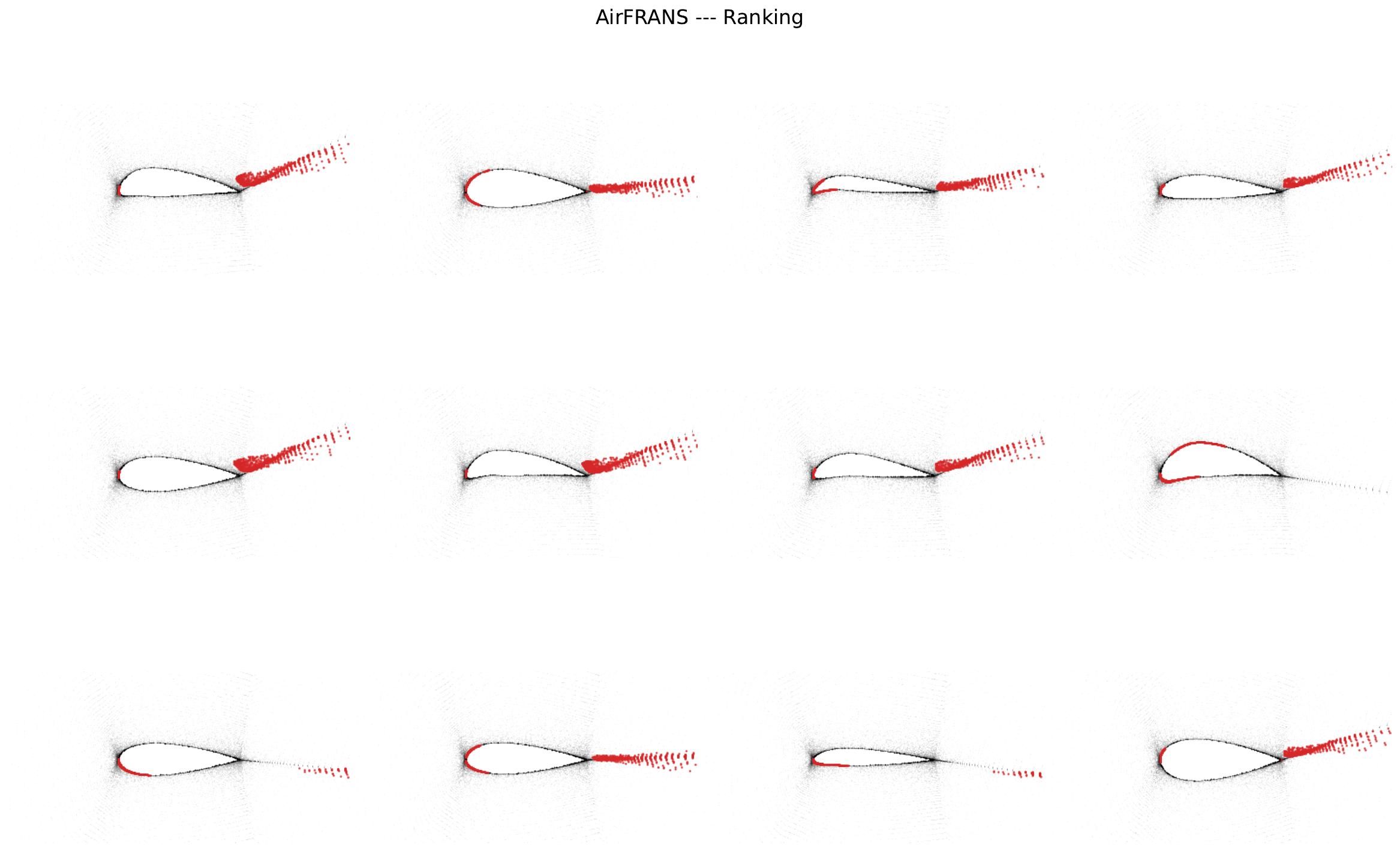}
    \end{minipage}

    \caption{
    Fine-mask allocations for twelve AirFRANS validation samples.
    Without ranking supervision, selected nodes remain concentrated
    predominantly around the airfoil and leading-edge region. Ranking
    supervision systematically redirects part of the fixed budget
    toward downstream wake structures.
    }
    \label{fig:fine_mask_grid_airfrans}
\end{figure*}

\begin{figure*}[p]
    \centering

    \begin{minipage}[t]{0.49\textwidth}
        \centering
        \textbf{No ranking}\\[-0.3em]
        \includegraphics[width=\linewidth]{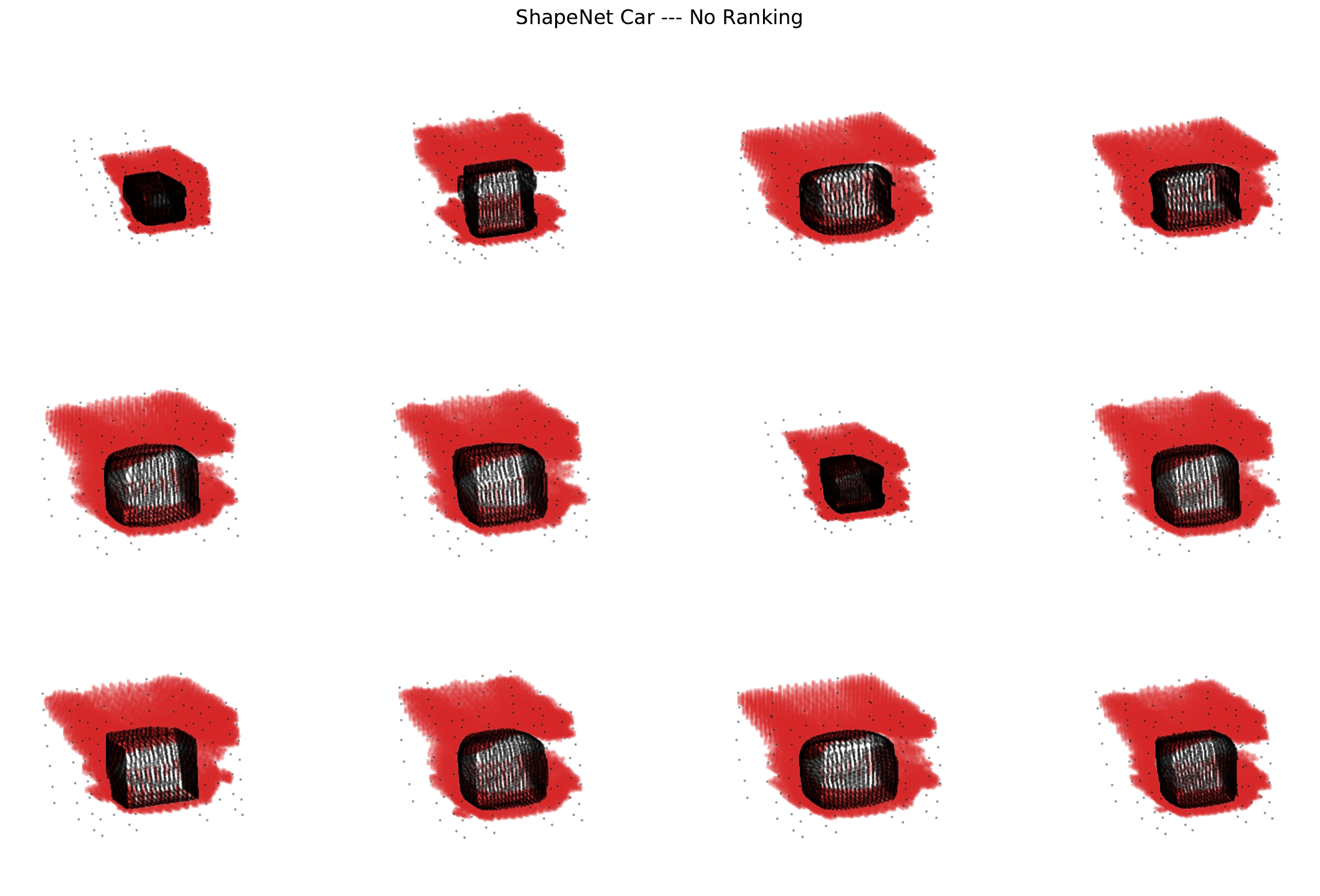}
    \end{minipage}
    \hfill
    \begin{minipage}[t]{0.49\textwidth}
        \centering
        \textbf{Ranking}\\[-0.3em]
        \includegraphics[width=\linewidth]{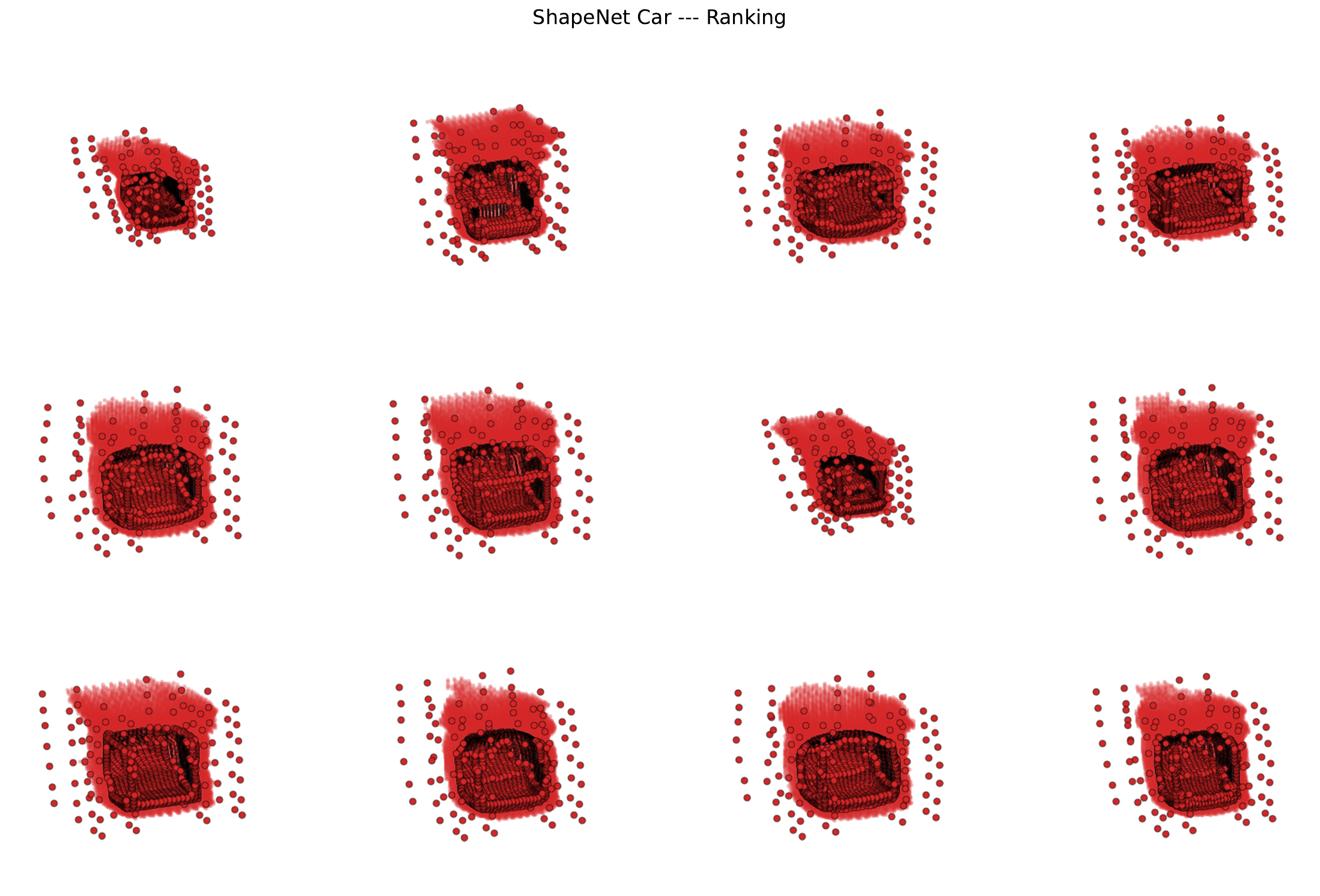}
    \end{minipage}

    \caption{
    Fine-mask allocations for twelve ShapeNet Car validation samples.
    Ranking supervision consistently increases the concentration of
    selected nodes on the vehicle surface, whereas the no-ranking
    variant allocates a larger fraction of its budget to surrounding
    volume nodes. Surface-selected nodes are emphasized by larger
    markers with black edges.
    }
    \label{fig:fine_mask_grid_shapenet}
\end{figure*}

\begin{figure*}[p]
    \centering

    \begin{minipage}[t]{0.49\textwidth}
        \centering
        \textbf{No ranking}\\[-0.3em]
        \includegraphics[width=\linewidth]{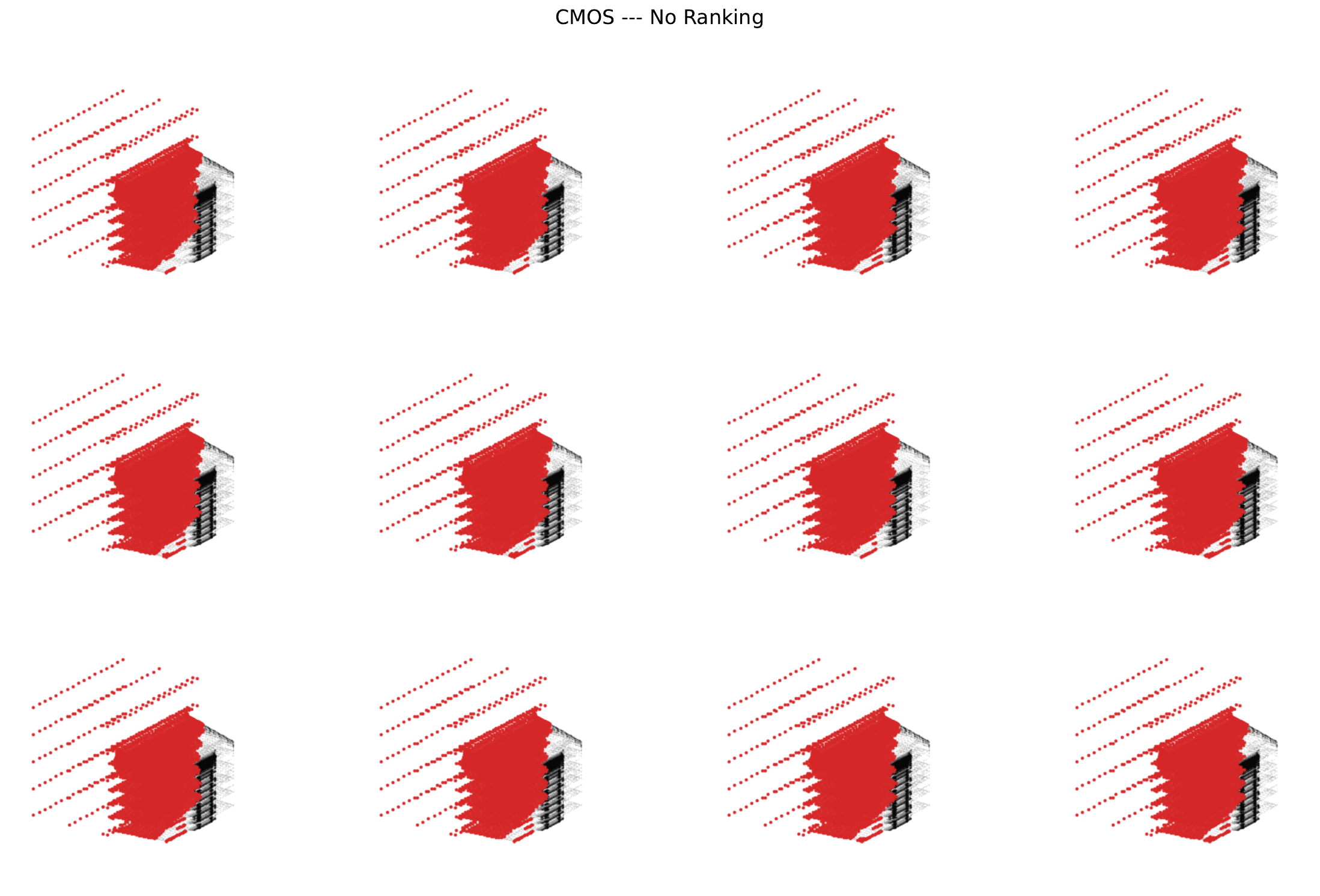}
    \end{minipage}
    \hfill
    \begin{minipage}[t]{0.49\textwidth}
        \centering
        \textbf{Ranking}\\[-0.3em]
        \includegraphics[width=\linewidth]{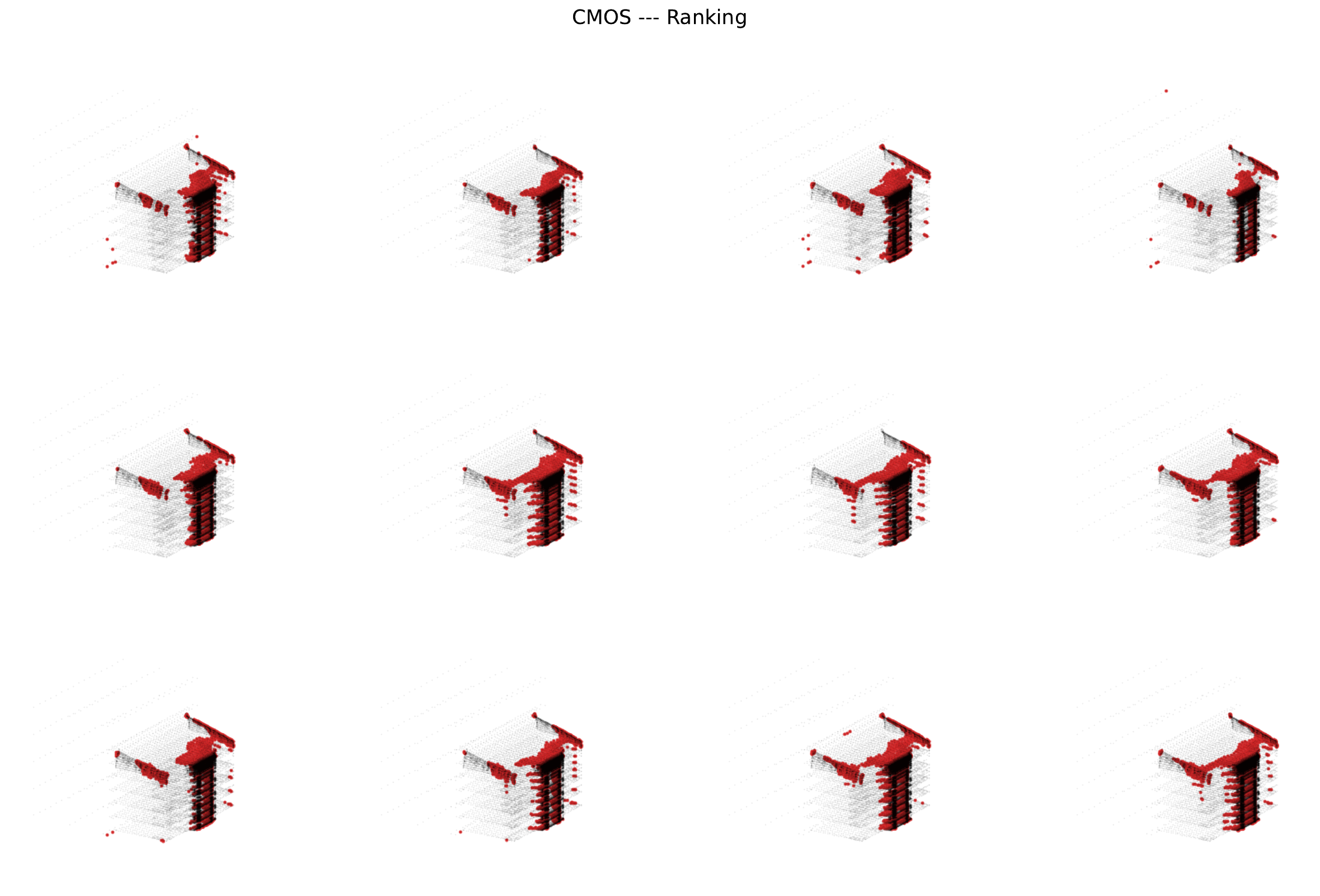}
    \end{minipage}

    \caption{
    Fine-mask allocations for twelve CMOS validation samples. The
    no-ranking model distributes fine-grained computation across a
    broader portion of the device volume and multiple
    interface-adjacent regions, whereas ranking supervision produces
    more spatially concentrated selections.
    }
    \label{fig:fine_mask_grid_cmos}
\end{figure*}

\begin{figure*}[p]
    \centering

    \begin{minipage}[t]{0.49\textwidth}
        \centering
        \textbf{No ranking}\\[-0.3em]
        \includegraphics[width=\linewidth]{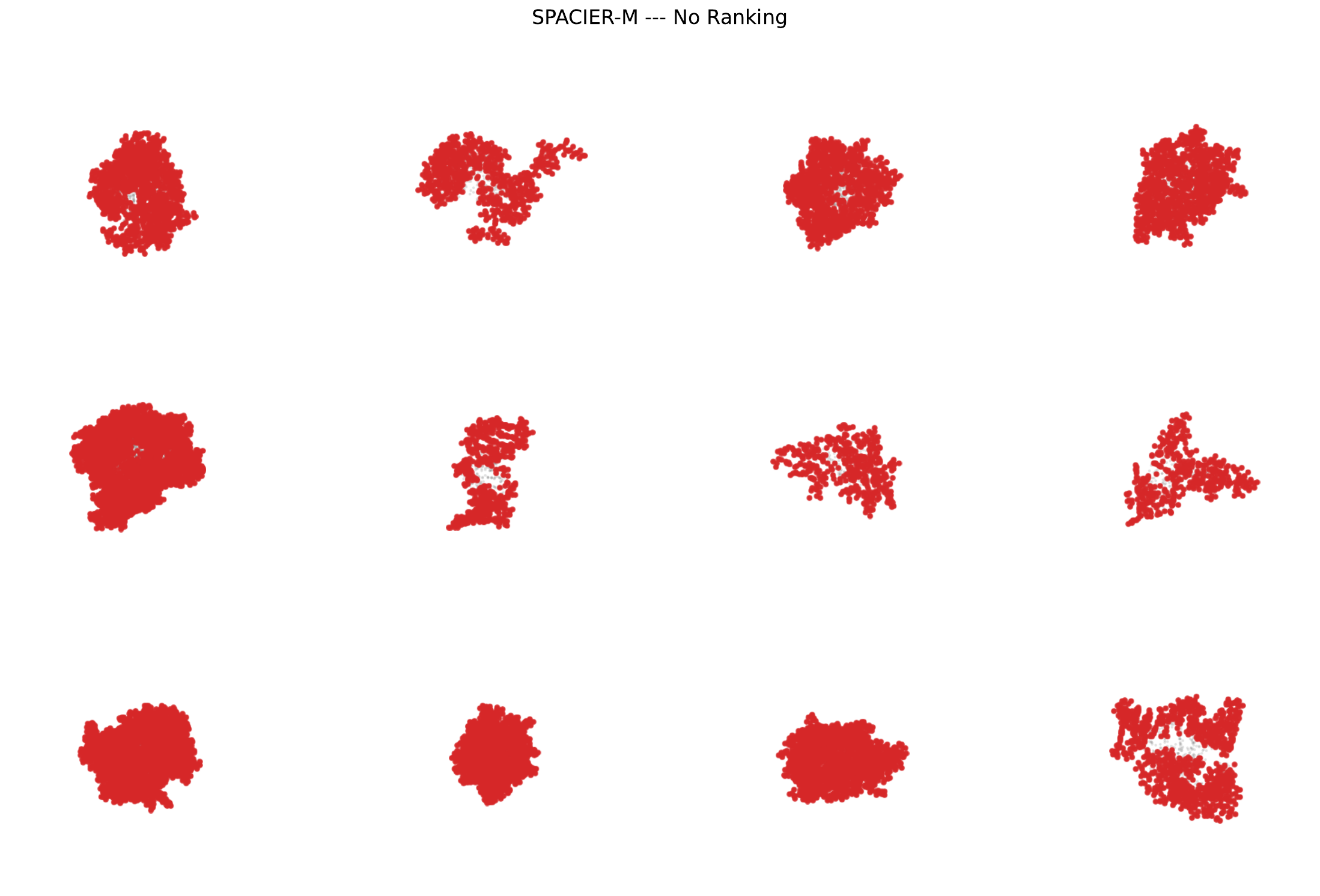}
    \end{minipage}
    \hfill
    \begin{minipage}[t]{0.49\textwidth}
        \centering
        \textbf{Ranking}\\[-0.3em]
        \includegraphics[width=\linewidth]{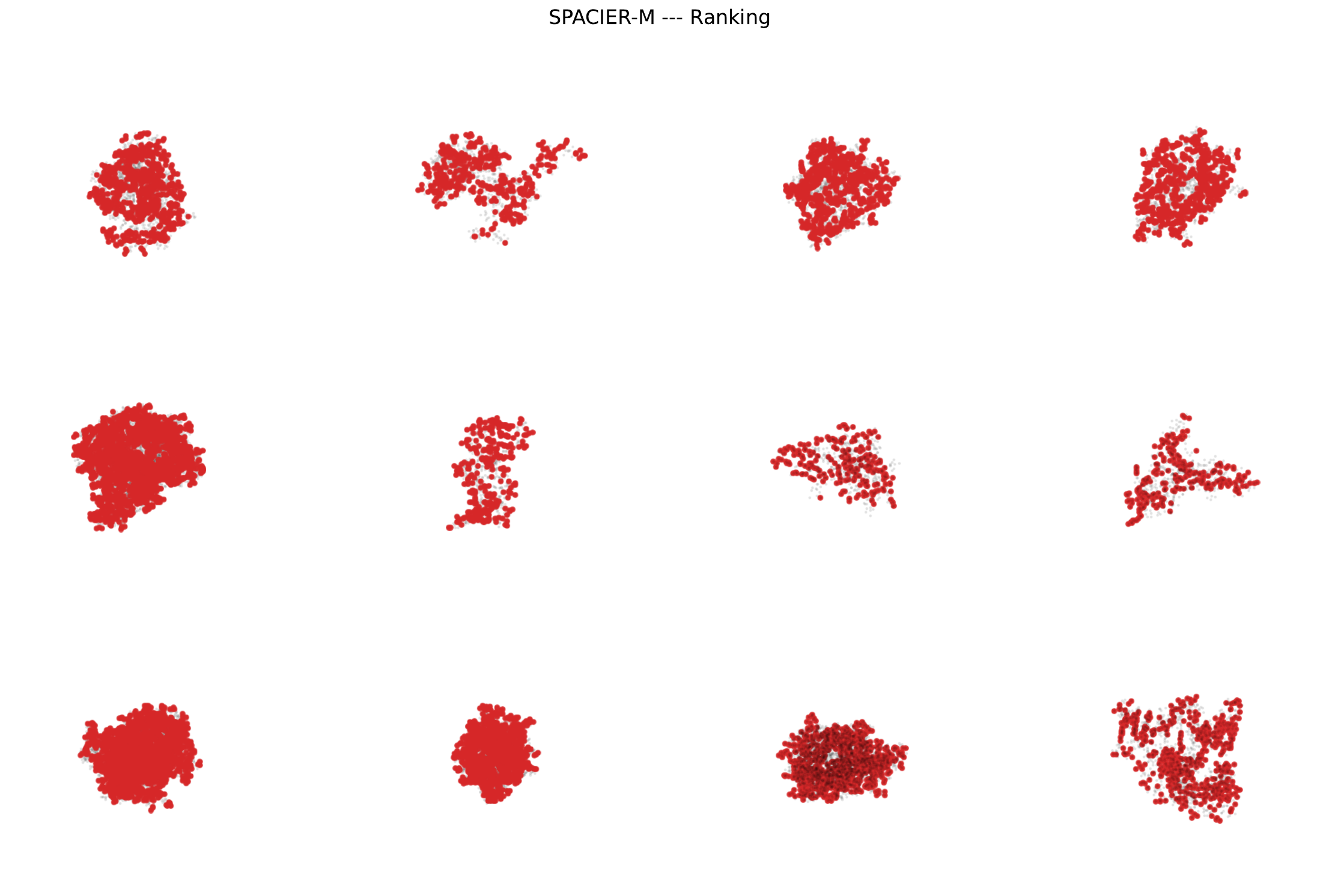}
    \end{minipage}

    \caption{
    Fine-mask allocations for twelve SPACIER-M validation samples.
    Both variants produce broadly distributed selections across the
    molecular systems, consistently with the fine-attention budget of
    approximately $75\%$. Ranking supervision produces comparatively
    limited changes in the overall spatial coverage.
    }
    \label{fig:fine_mask_grid_spacier}
\end{figure*}

Figures~\ref{fig:fine_mask_grid_airfrans}--\ref{fig:fine_mask_grid_spacier}
show the complete selected sets using the same visualization conventions
as the main figure. Selected fine-attention nodes are highlighted in
red, while the remaining domain is shown in black with reduced opacity.
Within each dataset, the ranking and no-ranking variants use the same
fine-attention budget. The masks are inferred independently for every
sample from its input representations and are subsequently reused
across all DRAFT blocks.

Across samples, the grids reveal consistent dataset-dependent
allocation strategies. On AirFRANS, the no-ranking model repeatedly
concentrates computation near the airfoil and leading-edge region,
whereas ranking supervision allocates a larger fraction of the budget
to downstream wake structures. On ShapeNet Car, ranking consistently
increases the concentration of selected nodes on the vehicle surface.
For CMOS, the no-ranking model exhibits broader volumetric and
interface-adjacent coverage, while ranking produces more localized
allocations. Finally, both SPACIER-M variants select a broadly
distributed collection of atoms, consistently with the substantially
larger fine-attention budget used on this dataset. These observations
indicate that the allocation patterns discussed in the main paper are
not restricted to the individual examples shown in
Figure~\ref{fig:fine_mask_all_datasets}.

\end{document}